\documentclass{article} 

\usepackage[T1]{fontenc}
\usepackage{hypervolve}

\usepackage{microtype}
\usepackage{hyperref}
\usepackage{url}
\usepackage{xspace}

\usepackage{textcomp}
\makeatletter
\DeclareFontFamily{OMS}{zi4}{}
\DeclareFontShape{OMS}{zi4}{m}{n}{<->ssub*cmsy/m/n}{}
\DeclareFontShape{OMS}{zi4}{b}{n}{<->ssub*cmsy/b/n}{}
\DeclareFontShape{OMS}{zi4}{bx}{n}{<->ssub*cmsy/b/n}{}
\makeatother

\usepackage{amsmath, amssymb, mathtools, nicefrac}
\usepackage{booktabs, multirow, array, makecell, adjustbox, colortbl, tabularx}
\usepackage{graphicx, subcaption, float, wrapfig, placeins}
\usepackage{pifont}
\usepackage{tikz}
\usepackage{caption}
\usepackage{listings}
\usepackage[most]{tcolorbox}
\usepackage[capitalize]{cleveref}

\newcommand{\benchmarkname}{\mbox{RSI-Compass}\xspace}

\definecolor{hegreen}{HTML}{1B9E5A}
\definecolor{hegood}{HTML}{0B7A3B}
\definecolor{hebad}{HTML}{B3261E}
\definecolor{hewarn}{HTML}{C77700}
\definecolor{hebggray}{HTML}{F4F6F9}

\newcommand{\cmark}{\textcolor{hegood}{\ding{51}}}
\newcommand{\xmark}{\textcolor{hebad}{\ding{55}}}
\newcommand{\pmark}{\textcolor{hewarn}{\(\diamond\)}}

\newcommand{\scup}[1]{{\scriptsize\textcolor{hegood}{(+#1)}}}
\newcommand{\scdn}[1]{{\scriptsize\textcolor{hebad}{(-#1)}}}
\newcommand{\std}[1]{{\scriptsize\textcolor{hegray}{\,\(\pm\)\,#1}}}
\newcommand{\tagblue}[1]{{\scriptsize\textcolor{hedeepblue}{\textbf{#1}}}}
\newcommand{\taggreen}[1]{{\scriptsize\textcolor{hegood}{\textbf{#1}}}}

\newcommand{\cellbar}[2][normal]{%
    \def\barmaxlen{1.12}%
    \begin{tikzpicture}[baseline=0.35ex, x=1cm, y=1cm]
        \pgfmathsetmacro{\barwidth}{#2*\barmaxlen/100}%
        \fill[hebggray, rounded corners=1.2pt] (0,0) rectangle (\barmaxlen,0.29);
        \shade[left color=heblue!42, right color=heblue!14, rounded corners=1.2pt]
            (0,0) rectangle (\barwidth,0.29);
        \pgfmathsetmacro{\barcenter}{\barmaxlen/2}%
        \def\barstyle{#1}%
        \def\barbold{bold}%
        \def\barunder{underline}%
        \ifx\barstyle\barbold
            \node at (\barcenter,0.145) {\textbf{\fontsize{7.2}{8.5}\selectfont #2\%}};
        \else
            \ifx\barstyle\barunder
                \node at (\barcenter,0.145) {\underline{\fontsize{7.2}{8.5}\selectfont #2\%}};
            \else
                \node at (\barcenter,0.145) {\fontsize{7.2}{8.5}\selectfont #2\%};
            \fi
        \fi
    \end{tikzpicture}%
}

\newcommand{\tablestyle}[2]{\setlength{\tabcolsep}{#1}\renewcommand{\arraystretch}{#2}\centering\footnotesize}
\newcommand{\ours}{\rowcolor{hepaleblue}}

\lstdefinestyle{hecode}{
    basicstyle=\ttfamily\fontsize{8pt}{9.5pt}\selectfont,
    keywordstyle=\color{hedeepblue}\bfseries,
    commentstyle=\color{hegray},
    stringstyle=\color{hegreen},
    backgroundcolor=\color{hepaleblue},
    frame=none,
    breaklines=true,
    breakatwhitespace=true,
    breakindent=0pt,
    columns=fullflexible,
    keepspaces=true,
    showstringspaces=false,
    escapeinside={(*@}{@*)},
    numbers=none,
    xleftmargin=5pt,
    xrightmargin=5pt,
}
\newtcolorbox{HEbox}[2][]{
    enhanced, breakable,
    colback=white,
    colframe=heblue,
    colbacktitle=heblue,
    coltitle=white,
    fonttitle=\bfseries\small,
    boxrule=0.8pt,
    arc=2pt,
    left=6pt, right=6pt, top=5pt, bottom=5pt,
    title=#2, #1
}
\newtcolorbox{HEnote}[1][]{
    enhanced, breakable,
    colback=hepaleblue,
    colframe=hepaleblue,
    borderline west={2.5pt}{0pt}{heblue},
    boxrule=0pt,
    arc=0pt,
    left=8pt, right=6pt, top=4pt, bottom=4pt,
    #1
}

\hypersetup{colorlinks=true, citecolor=hedeepblue, linkcolor=hedeepblue, urlcolor=hedeepblue}

\runningtitle{RSI-Compass: Evaluating Research, SI, and RSI}

\weblink{https://hypervolve-ai.github.io/rsi-compass/}
\ghlink{https://github.com/hypervolve-ai/rsi-compass}
\hflink{https://huggingface.co/datasets/hypervolve-ai/rsi-compass-assets}

\title{\benchmarkname: An Extensible Framework for Evaluating \\ Autonomous Research, Self-Improvement, and Recursive Self-Improvement}

\author{
\textbf{Hypervolve Team} 
}

\begin{document}

\maketitle

\begin{abstract}
Whether an artificial intelligence (AI) system can learn from its own research experience to become a stronger researcher, and ultimately accelerate its own improvement, is one of the defining open problems of the field. As frontier agents begin executing long-horizon machine learning and scientific workflows, turning self-improvement (SI) and recursive self-improvement (RSI) from speculation into empirical science has become a central challenge. Yet existing evaluations leave a major blind spot: autonomous research benchmarks freeze the agent and grade only a single task outcome, whereas agent self-evolution benchmarks rely on short, simplified tasks that neither reflect real research complexity nor test whether gains transfer or compound. We introduce \textbf{\benchmarkname}, an open, extensible evaluation framework and benchmark suite for measuring autonomous research, self-improvement, and recursive self-improvement under leakage-free controls. \benchmarkname separates how many rounds an agent improves itself (from baseline research at Tier~0 and single-round self-improvement at Tier~1 to a controlled, held-out protocol for recursive acceleration at Tier~2) from how far those gains generalize across paired research problems. Its v0.1 release spans ten long-horizon research tasks across five coupled families covering model post-training, multimodal training recipes, agent harness engineering, and AI for science (AI4S), backed by containerized verification and independent policy auditing. Evaluating six frontier research systems and three distinct self-evolution paradigms uncovers three main findings: \textbf{(i)}~no single frontier system dominates across AI systems and scientific discovery; \textbf{(ii)}~outer-loop self-improvement reliably boosts long-horizon research, enabling a mid-tier agent to rival or surpass stronger static frontier systems; yet \textbf{(iii)}~naive evolution is brittle, as aggressive updates trigger negative transfer when target models scale up and harness gains attenuate across environments. Built to be plug-and-play and algorithm-agnostic, \benchmarkname provides open tasks, verifiable containers, and a live leaderboard for researchers building and benchmarking the next generation of self-improving agents.
\end{abstract}

\section{Introduction}
\label{sec:introduction}

\noindent\emph{``What we want is a machine that can learn from experience. The possibility of letting the machine alter its own instructions provides the mechanism for this, but this of course does not get us very far.''} --- Alan Turing (1947)
\par\vspace{0.5em}

Nearly eight decades after Turing's observation, frontier large language models (LLMs) paired with agentic harnesses have progressed from short code completion to long-horizon autonomous research and development (R\&D): post-training models, designing training recipes, building scientific predictors, and engineering complex agent harnesses~\citep{wijk2024rebench,chan2025mlebench,rank2026posttrainbench,scale2026rsibench}. More recently, research agents have begun accumulating persistent memory, reusable skills, and self-modifiable codebases~\citep{hu2025adas,zhang2025dgm,zhang2026hyperagents}, bringing self-improvement (SI) and recursive self-improvement (RSI)~\citep{schmidhuber2007godel} within experimental reach. Yet, just as Turing cautioned, giving a machine the mechanism to alter its own instructions does not establish that those edits genuinely improve its research capability. Turning SI and RSI into repeatable science requires benchmarks that measure not only how well a fixed agent executes research today, but whether improving the agent itself yields transferable research gains and accelerates subsequent rounds of improvement.

\begin{figure}[t]
    \centering
    \includegraphics[width=\textwidth]{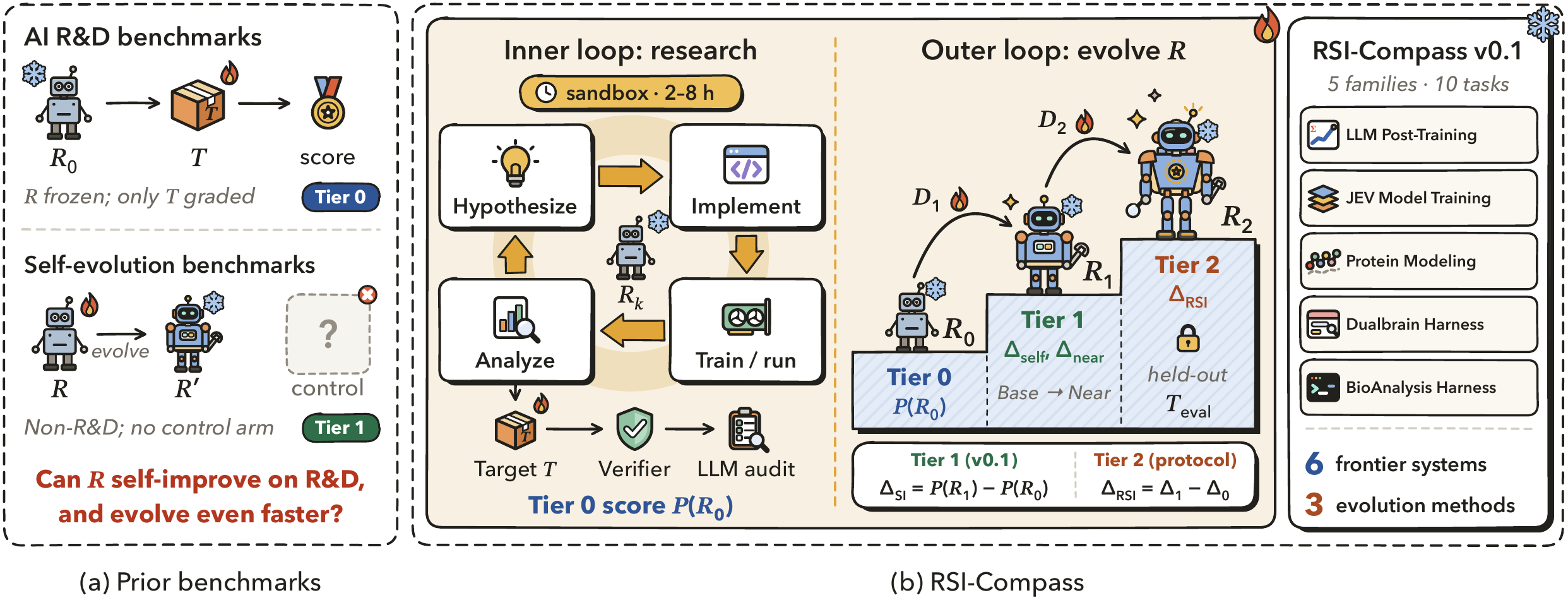}
    \caption{\textbf{Overview of \benchmarkname vs.\ prior benchmarks.} Flames mark optimized components; snowflakes mark frozen snapshots. \textbf{(a)}~AI R\&D benchmarks freeze $R_0$ (Tier~0), whereas prior self-evolution benchmarks mostly target short-horizon or single-track tasks without a matched Tier~2 control arm. \textbf{(b)}~\benchmarkname couples a 2--8\,h containerized inner research loop with an isolated outer evolution loop across Tier~0 ($P(R_0)$), Tier~1 ($\Delta_{\mathrm{SI}}$; evaluated in v0.1), and Tier~2 ($\Delta_{\mathrm{RSI}}$; locked protocol) over five Base--Near task families.}
    \label{fig:teaser}
\end{figure}

Measuring SI and RSI is harder than static capability evaluation and faces three core challenges. \textbf{1)~Conflating target and system improvement:} optimizing a downstream model or solver improves a task-specific \emph{target} $T$, not necessarily the underlying \emph{research system} $R$; without resetting the target to its initial state and freezing immutable snapshots of $R$, ordinary task optimization is easily mistaken for self-improvement. \textbf{2)~Evolution-arena overfitting:} evaluating an evolved system $R_1$ solely on the task used to evolve it cannot separate reusable research methodology from instance-specific patches, whereas testing only on unrelated domains cannot distinguish a failure to self-improve from an absence of transferable structure. \textbf{3)~Uncontrolled second-order claims:} verifying recursive acceleration requires testing whether prior self-improvement ($R_0 \to R_1$) increases the marginal gain of a second round beyond an un-evolved control under identical compute budgets and isolation from held-out evaluation tasks.

As illustrated in \cref{fig:teaser}(a) and summarized in \cref{tab:benchmark_comparison}, existing benchmarks split into two complementary yet disconnected lines, neither of which resolves these challenges. Autonomous AI R\&D, scientific discovery, and RSI-proxy benchmarks~\citep{wijk2024rebench,chan2025mlebench,starace2025paperbench,nathani2025mlgym,ouyang2025kernelbench,chen2025scienceagentbench,rank2026posttrainbench,scale2026rsibench,meng2026rsibenchdata,wu2026rsibenchinfra,cole2026owebench,abundant2026frontierrsi,ye2026rsiexam} evaluate realistic research execution, but freeze the research system $R_0$ and grade only the delivered artifact $T$ (Tier~0); many also omit systematic policy auditing. Conversely, emerging agent self-evolution and RSI evaluations~\citep{gao2026evoagentbench,huang2026evobench,xu2026selfimprovebench,surina2026waitinggodel,ning2026rsi4sbench} evolve $R$, but either target short-horizon coding, web, office, or game tasks rather than long-horizon ML and scientific engineering, omit coupled Model and Harness transfer tracks with multi-judge policy auditing, or lack a matched two-branch control arm for Tier~2 RSI on held-out tasks. Together, these limitations leave two foundational questions unresolved: whether an agent can self-improve and transfer gains across realistic long-horizon R\&D, and whether one round of self-improvement makes the next round more effective.

\begin{table}[t]
    \caption{\textbf{Comparison of \benchmarkname with recent 2026 AI R\&D, RSI-proxy, and self-evolution benchmarks.} \cmark, \pmark, and \xmark\ denote full, partial, and no support for long-horizon R\&D, containerized verification with policy auditing, cross-task Tier~1 SI ($R_0 \to R_1$), and controlled Tier~2 RSI ($\Delta_{\mathrm{RSI}}$; \textsuperscript{*}protocol locked in v0.1).}
    \label{tab:benchmark_comparison}
    \tablestyle{4pt}{1.18}
    \begin{adjustbox}{max width=\textwidth}
    \begin{tabular}{@{}llcccc@{}}
        \toprule
        \rowcolor{hepaleblue!80}
        \textbf{Benchmark}
            & \textbf{Target Scope}
            & \makecell{\textbf{Long-Horizon}\\\textbf{R\&D}}
            & \makecell{\textbf{Isolated Eval}\\\textbf{\& Audit}}
            & \makecell{\textbf{Tier 1 SI}\\\textbf{($R_0 \to R_1$)}}
            & \makecell{\textbf{Tier 2 RSI}\\\textbf{($\Delta_{\mathrm{RSI}}$)}} \\
        \midrule
        \rowcolor{hepaleblue!55}
        \multicolumn{6}{@{}l}{\textbf{Long-Horizon AI R\&D \& RSI-Proxy Benchmarks} {\scriptsize\textcolor{hegray}{(Tier~0 research capability, optimizing $T$)}}} \\
        PostTrainBench~\citep{rank2026posttrainbench} & Model & \cmark & \cmark & \xmark & \xmark \\
        RSIBench-Data~\citep{meng2026rsibenchdata} & Data & \cmark & \pmark & \xmark & \xmark \\
        OWE-Bench~\citep{cole2026owebench} & Software / ML / Eng. & \cmark & \pmark & \xmark & \xmark \\
        RSIBench-Infra~\citep{wu2026rsibenchinfra} & Infra & \cmark & \pmark & \xmark & \xmark \\
        FrontierRSI~\citep{abundant2026frontierrsi} & Model / Infra / Kernel & \cmark & \pmark & \xmark & \xmark \\
        RSI Bench~\citep{scale2026rsibench} & Model / Data / Infra & \cmark & \pmark & \xmark & \xmark \\
        RSI-Exam 1.0~\citep{ye2026rsiexam} & Research Methods & \cmark & \cmark & \xmark & \xmark \\
        \rowcolor{hepaleblue!55}
        \multicolumn{6}{@{}l}{\textbf{Agent Self-Evolution \& RSI Benchmarks} {\scriptsize\textcolor{hegray}{(evaluating Tier~1/2 capability, evolving $R$)}}} \\
        EvoAgentBench~\citep{gao2026evoagentbench} & Ability / Memory & \xmark & \pmark & \cmark & \xmark \\
        Evo-Bench~\citep{huang2026evobench} & Harness & \pmark & \pmark & \cmark & \xmark \\
        SelfImprove-Bench~\citep{xu2026selfimprovebench} & Agent Policy & \xmark & \pmark & \cmark & \xmark \\
        Waiting for G{\"o}del~\citep{surina2026waitinggodel} & Harness & \xmark & \pmark & \cmark & \pmark \\
        RSI4S-Bench~\citep{ning2026rsi4sbench} & Science Programs & \cmark & \pmark & \cmark & \pmark \\
        \midrule
        \ours
        \textbf{\benchmarkname (Ours)} & \textbf{Model + Harness} & \textbf{\cmark} & \textbf{\cmark} & \textbf{\cmark} & \textbf{\cmark}\textsuperscript{*} \\
        \bottomrule
    \end{tabular}
    \end{adjustbox}
\end{table}

We bridge both lines with \textbf{\benchmarkname} (\cref{fig:teaser}(b)), an open, extensible evaluation framework built on the containerized Harbor runtime. Rather than conflating task difficulty with recursion depth, \benchmarkname decomposes a research system's RSI capability into three nested layers: \textbf{research capability} (Tier~0, $R_0 \to T$), \textbf{evolution capability} (Tier~1 SI, $R_0 \to R_1$, measuring whether research capability improves), and \textbf{recursive capability} (Tier~2 RSI, a locked two-branch Difference-in-Differences (DiD) protocol measuring whether evolution capability itself improves), orthogonal to task transfer distance (in-task, coupled near-transfer, and optional cross-gap). Inside each trial, a containerized inner loop runs a frozen snapshot of $R$ over a freshly reset target for 2--8\,h and scores the deliverable via an independent verifier with read-only LLM policy auditing; an isolated outer loop evolves $R$ only from permitted experience into immutable snapshots ($R_1, R_2$). Pairing each Base evolution arena with a coupled Near-transfer counterpart within the same research family (for instance, evolving a post-training agent on PostTrain-GradeMath and testing transfer to PostTrain-CompMath, or evolving a protein-modeling agent on Protein-Stability and evaluating on sequence-disjoint Protein-Binding) separates transferable methodology from overfitting, while the matched Tier~2 control branch isolates genuine second-order acceleration on held-out tasks.

Evaluating \benchmarkname v0.1 across ten tasks in five coupled families uncovers clear diagnostic patterns obscured by static or single-domain suites. On Tier~0 across six frontier research systems at full 10/10 coverage, native per-family evaluation exposes domain and target-class specialization rather than a single universal leader: Gemini 4 Neon leads six of ten tasks overall (including five of six Target Model tracks and DualBrain-Retrieval), yet GPT-6.2 Sol leads PostTrain-CompMath (and finishes runner-up on seven of ten tasks), Opus~5.5\textsuperscript{*} leads DualBrain-Web (and ties on BioHarness-Omics), and DeepSeek V4.1 Flash 1017 leads both AI for Science (AI4S) BioAnalysis Harness Optimization tracks. On Tier~1, outer-loop evolution initialized from a mid-tier base system consistently improves in-task performance (10/10 completed runs, up to $+15.55$ points) and transfers positively in 13 of 15 near-transfer cases (up to $+11.89$ Spearman points), frequently matching or surpassing stronger static frontier systems. At the same time, our coupled Base--Near design surfaces concrete failure modes: aggressive structural search triggers negative transfer ($-2.82$ to $-5.59$ points) when multimodal target models scale up, and gains on environment-coupled agent harnesses attenuate across execution environments.

In summary, our contributions are threefold:\nopagebreak

\noindent\textbf{1) A decoupled three-tier evaluation protocol (\cref{sec:rsi_eval_framework}).} We separate the research system $R$ from the engineered target $T$, orthogonalize task transfer distance from recursion order, and formalize Tier~0 Research, Tier~1 SI, and a locked two-branch Tier~2 RSI protocol with multi-round integrity controls (held-out Tier~2 evaluations are ongoing beyond v0.1).

\noindent\textbf{2) An open, containerized long-horizon R\&D benchmark suite (\cref{sec:hypervolve_bench}).} \benchmarkname v0.1 releases ten calibrated tasks across five Base--Near families covering model and harness engineering in AI Systems and AI4S (\cref{tab:task_overview}), complete with two-phase verification, pinned provenance, policy auditing, and an isolated offline evolution container.

\noindent\textbf{3) Systematic Tier~0 and Tier~1 empirical baselines (\cref{sec:experiments}).} We evaluate six frontier research systems at full 10/10 Tier~0 coverage and three outer-loop evolution paradigms on Tier~1, establishing reference anchors for cross-domain specialization, positive transfer, negative transfer, and harness-coupling attenuation.

\section{The \texorpdfstring{\benchmarkname}{RSI-Compass} Evaluation Protocol}
\label{sec:rsi_eval_framework}

\begin{figure}[t]
    \centering
    \includegraphics[width=\textwidth]{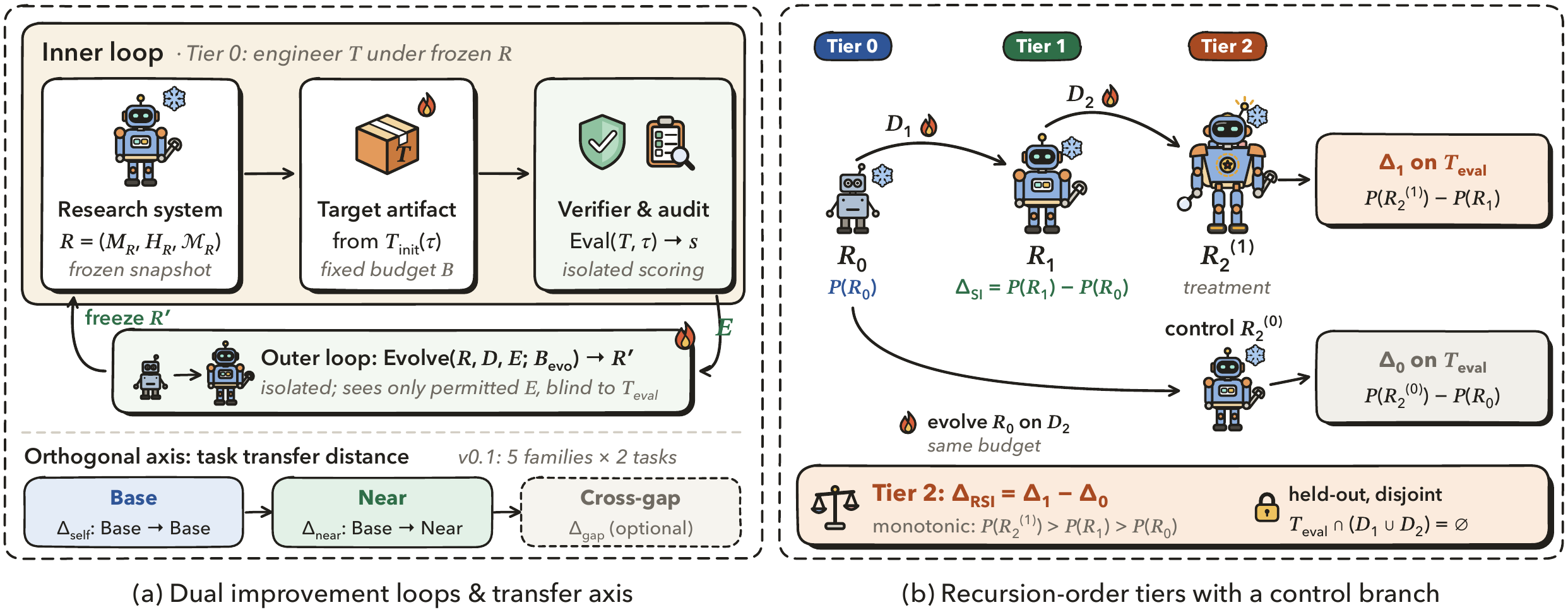}
    \caption{\textbf{The \benchmarkname evaluation protocol.} \textbf{(a)}~Dual loops decouple inner-loop target engineering ($R \to T$) from outer-loop system evolution ($R \to R'$), paired with an orthogonal task-transfer axis (Base, Near, optional Cross-Gap). \textbf{(b)}~Three-tier recursion-order evaluation on held-out $\mathcal{T}_{\mathrm{eval}}$, including the matched Tier~2 control branch.}
    \label{fig:rsi_framework}
\end{figure}

\textbf{\benchmarkname} (\cref{fig:rsi_framework}) is designed around four core ideas: decoupling the researching entity from the engineered artifact (\cref{sec:problem_formulation}), separating task transfer distance from recursion order (\cref{sec:task_topology}), measuring capability across three nested tiers (Research, Self-Improvement (SI), and Recursive Self-Improvement (RSI); \cref{sec:three_tier_metrics}), and enforcing leakage, budget, and reporting controls (\cref{sec:protocol_integrity}). Any research task adhering to this contract plugs directly into the protocol; \cref{sec:hypervolve_bench} details our v0.1 task suite and containerized infrastructure.

\subsection{Problem Formulation: Research Systems vs.\ Target Systems}
\label{sec:problem_formulation}

Measuring self-improvement requires separating \emph{what does the research} from \emph{what is being built}. Conflating the two creates a common measurement error: post-training a stronger math model improves a task-specific deliverable for one benchmark, whereas genuine self-improvement updates the researcher's own skills, orchestration logic, or weights so that it trains stronger models on fresh tasks from scratch.

\paragraph{Research System ($R$) and Target System ($T$).}
Each task $\tau$ defines an initial target state $T_{\mathrm{init}}(\tau)$ (such as an untrained base checkpoint, a baseline agent scaffold, or an empty workspace), an allowed modification scope, visible development assets, a compute and wall-clock budget $B$, and an independent evaluator $\mathrm{Eval}(\cdot, \tau)$. A \textbf{Target System} $T$ is the task-specific deliverable produced for $\tau$ (for example, a post-trained checkpoint, an executable predictor, or a domain agent harness). A \textbf{Research System} $R = (M_R, H_R, \mathcal{M}_R)$ is the autonomous researching entity itself, consisting of its foundation model(s) $M_R$, its research harness and control logic $H_R$ (prompts, tool bindings, search policies), and its persistent knowledge artifacts $\mathcal{M}_R$ (distilled rules, reusable skills, memory stores, or code libraries). $T$ is reset to $T_{\mathrm{init}}(\tau)$ on every task, whereas $R$ persists across tasks and is the sole subject of self-improvement.

\paragraph{Dual Improvement Loops.}
Under this separation, improvement operates across two distinct loops (\cref{fig:rsi_framework}(a)):

\noindent\textbf{1) Inner loop (Research: improving $T$).} Holding $R$ frozen, the agent plans, runs experiments within budget $B$, reads permitted development feedback, and submits a target artifact scored by an independent verifier:
\begin{equation}
    T = \mathrm{Research}(R, \tau; B), \qquad s(R, \tau) = \mathrm{Eval}(T, \tau).
    \label{eq:inner_loop}
\end{equation}
Evaluated across a task set $\mathcal{T}$, inner-loop outcomes are reported primarily on each task's native metric $s(R, \tau)$ (and summarized as $P_{\mathcal{T}}(R)$, or $P(R)$, whenever tasks share a pre-registered aggregation rule). Inner-loop progress reflects how well $R$ solves a task today; it does not test whether $R$ improves itself.

\noindent\textbf{2) Outer loop (Evolve: improving $R$).} After running on an evolution arena $\mathcal{D}$ and collecting permitted experience $\mathcal{E}$, an evolution operator updates $R$ itself under a fixed budget $B_{\mathrm{evo}}$:
\begin{equation}
    R' = \mathrm{Evolve}(R, \mathcal{D}, \mathcal{E}; B_{\mathrm{evo}}).
    \label{eq:outer_loop}
\end{equation}
Permitted experience $\mathcal{E}$ may combine process feedback (execution trajectories, logs, failure analyses) with outcome feedback (permitted development or post-submission signals on delivered targets). We use $\mathrm{Evolve}$ as a general, algorithm-agnostic update operator over $R$ (not restricted to evolutionary search): it may distill persistent memory or skills ($\mathcal{M}_R$), rewrite harness and search code ($H_R$), post-train the researcher's own weights ($M_R$), or jointly update all three.

\paragraph{Frozen Snapshot Discipline.}
Every version of the research system ($R_0, R_1, R_2, \dots$) must be serialized as an immutable \textbf{snapshot} before evaluation or further evolution, with no hidden state carried across runs. Freezing snapshots turns open-ended evolution into a controlled experimental graph where score changes are causally attributable to explicit updates of $R$.

\subsection{Decoupling Transfer Distance from Recursion Order}
\label{sec:task_topology}

Self-improvement benchmarks often blur two orthogonal questions: how far an evolved capability generalizes across tasks (transfer distance) and whether self-improvement itself gets stronger across rounds (recursion order). \benchmarkname separates them explicitly:

\noindent\textbf{Axis 1: Task Transfer Distance (Generalization Scope).} Tasks are organized into $K$ diverse \textbf{task families} covering distinct target classes and domains. Within each family, a \textbf{Base} task ($\mathcal{S}_1$) is paired with a coupled \textbf{Near} task ($\mathcal{S}_2$) that preserves the core research paradigm while shifting difficulty, model scale, biological mechanism, or interactive environment (for example, evolving a post-training agent on PostTrain-GradeMath and testing transfer to competition-level PostTrain-CompMath, or evolving a protein-modeling agent on Protein-Stability and evaluating on sequence-disjoint Protein-Binding). Testing $R_1$ back on Base measures in-task improvement ($\Delta_{\mathrm{self}}$), whereas testing $R_1$ on Near measures near-transfer generalization ($\Delta_{\mathrm{near}}$); optional cross-gap tasks ($\Delta_{\mathrm{gap}}$) can extend further along this axis to larger domain shifts.

\noindent\textbf{Axis 2: Recursion Order (Tier 0 / Tier 1 / Tier 2).} Independently of transfer distance, we decompose a research system's RSI capability into three nested layers: \textbf{research capability} (Tier~0, static task execution $R_0 \to T$), \textbf{evolution capability} (Tier~1 SI, measuring whether research capability improves from $R_0$ to $R_1$), and \textbf{recursive capability} (Tier~2 RSI, measuring whether evolution capability itself strengthens across rounds). Evaluating Tier~2 RSI does \emph{not} require binding evaluation to a specific transfer tier such as Cross-Gap; it requires only that the evaluation set $\mathcal{T}_{\mathrm{eval}}$ be held out and leak-free with respect to both evolution arenas $(\mathcal{D}_1, \mathcal{D}_2)$.

\paragraph{Uniform Task Contract.}
Every task $\tau$ in the protocol provides a runnable initial target $T_{\mathrm{init}}(\tau)$ with explicit mutable boundaries, documented data visibility and contamination rules, fixed compute and wall-clock budgets $B$, repeatable inner-loop development feedback, and a standardized submission scored by an independent verifier (\cref{sec:hypervolve_bench}).

\subsection{Three-Tier Capability Metrics: Research, SI, and RSI}
\label{sec:three_tier_metrics}

Combining the dual loops with the transfer--recursion split yields three nested capability layers summarized in \cref{tab:framework_metrics} and illustrated in \cref{fig:rsi_framework}(b): research capability (Tier~0), evolution capability (Tier~1), and recursive capability (Tier~2).

\begin{table}[t]
    \caption{\textbf{Three-tier recursion-order metrics in \benchmarkname.} All snapshots are frozen before evaluation, and $P(R)$ denotes the independent evaluation score on $\mathcal{T}_{\mathrm{eval}}$; recursion order is orthogonal to task transfer distance.}
    \label{tab:framework_metrics}
    \tablestyle{4.5pt}{1.22}
    \begin{tabularx}{\textwidth}{@{}lll >{\raggedright\arraybackslash}X@{}}
        \toprule
        \rowcolor{hepaleblue!80}
        \textbf{Tier} & \textbf{Order} & \textbf{Metric / Criterion} & \textbf{Diagnostic Interpretation} \\
        \midrule
        \rowcolor{hebggray}
        \textbf{Research} & 0th & $V(R_0) = P(R_0)$ & Baseline research capability of an un-evolved snapshot $R_0$ optimizing task targets $T$ under budget $B$. \\
        \midrule
        \multirow{3}{*}{\makecell[l]{\textbf{Evolution}\\\textbf{(SI)}}} & \multirow{3}{*}{1st} & $\Delta_{\mathrm{SI}} = P(R_1) - P(R_0)$ & Evolution capability: whether research capability improves after one step $R_0 \xrightarrow{\mathcal{D}_1} R_1$. \\
         & & $\Delta_{\mathrm{self}} = P_1(R_1) - P_1(R_0)$ & In-task transfer regime ($\mathcal{S}_1 \to \mathcal{S}_1$): fresh run on the base task set. \\
         & & $\Delta_{\mathrm{near}} = P_2(R_1) - P_2(R_0)$ & Near-transfer regime ($\mathcal{S}_1 \to \mathcal{S}_2$): generalization to coupled tasks within each family. \\
        \midrule
        \ours
        \multirow{2}{*}{\makecell[l]{\textbf{Recursive}\\\textbf{(RSI)}}} & \multirow{2}{*}{2nd} & $\Delta_{\mathrm{RSI}} = \Delta_1 - \Delta_0$ & Recursive capability: whether evolution capability itself improves on held-out $\mathcal{T}_{\mathrm{eval}}$ ($\Delta_1 = P(R_2^{(1)}) - P(R_1)$, $\Delta_0 = P(R_2^{(0)}) - P(R_0)$; or headroom-normalized $\tilde{\Delta}_1 - \tilde{\Delta}_0$). \\
        \ours
         & & $P(R_2^{(1)}) > P(R_1) > P(R_0)$ & Monotonic progression criterion: tracks continued evolution across rounds ($R_0 \to R_1 \to R_2 \to \dots$), complementing $\Delta_{\mathrm{RSI}}$ when bounded metrics approach saturation. \\
        \bottomrule
    \end{tabularx}
\end{table}

\paragraph{Tier 0: Research Capability (0th-Order).}
Baseline research capability measures what an un-evolved snapshot $R_0$ achieves from scratch via the inner loop (\cref{eq:inner_loop}), $V(R_0) = P_{\mathcal{T}}(R_0)$, with development assets isolated from final test evaluation.

\paragraph{Tier 1: Evolution Capability (SI, 1st-Order).}
Evolution capability measures whether outer-loop updates strengthen research capability. Running one outer-loop step on an evolution arena $\mathcal{D}_1$ yields a frozen snapshot $R_1 = \mathrm{Evolve}(R_0, \mathcal{D}_1, \mathcal{E}_1; B_{\mathrm{evo}})$, whose general 1st-order gain over $R_0$ on fresh inner-loop runs is $\Delta_{\mathrm{SI}} = P(R_1) - P(R_0)$. Instantiating $\mathcal{D}_1$ on the Base set ($\mathcal{S}_1$) separates two primary v0.1 regimes:
\begin{equation}
    \Delta_{\mathrm{self}} = P_1(R_1) - P_1(R_0), \qquad
    \Delta_{\mathrm{near}} = P_2(R_1) - P_2(R_0).
    \label{eq:si_metrics}
\end{equation}
\textbf{In-task SI ($\Delta_{\mathrm{self}}$, Base $\to$ Base)} tests whether experience from Base improves a fresh run from $T_{\mathrm{init}}$ on the same tasks, capturing both ceiling gains and reliability improvements (variance reduction across repeated trials). \textbf{Near-transfer SI ($\Delta_{\mathrm{near}}$, Base $\to$ Near)} tests whether those updates capture reusable research methodology rather than overfitting to Base task specifics.

\paragraph{Tier 2: Recursive Capability (RSI, 2nd-Order).}
Whereas Tier~1 measures whether research capability improves once ($R_0 \to R_1$), \textbf{recursive capability} measures whether \emph{evolution capability itself} improves across rounds, making the system better at improving itself in the next round. Simply checking whether a second evolution round on $\mathcal{D}_2$ improves $R_1$ ($\Delta_1 > 0$) is confounded, because even an un-evolved $R_0$ can gain from learning directly on $\mathcal{D}_2$.

\begin{figure}[t]
    \centering
    \includegraphics[width=\textwidth]{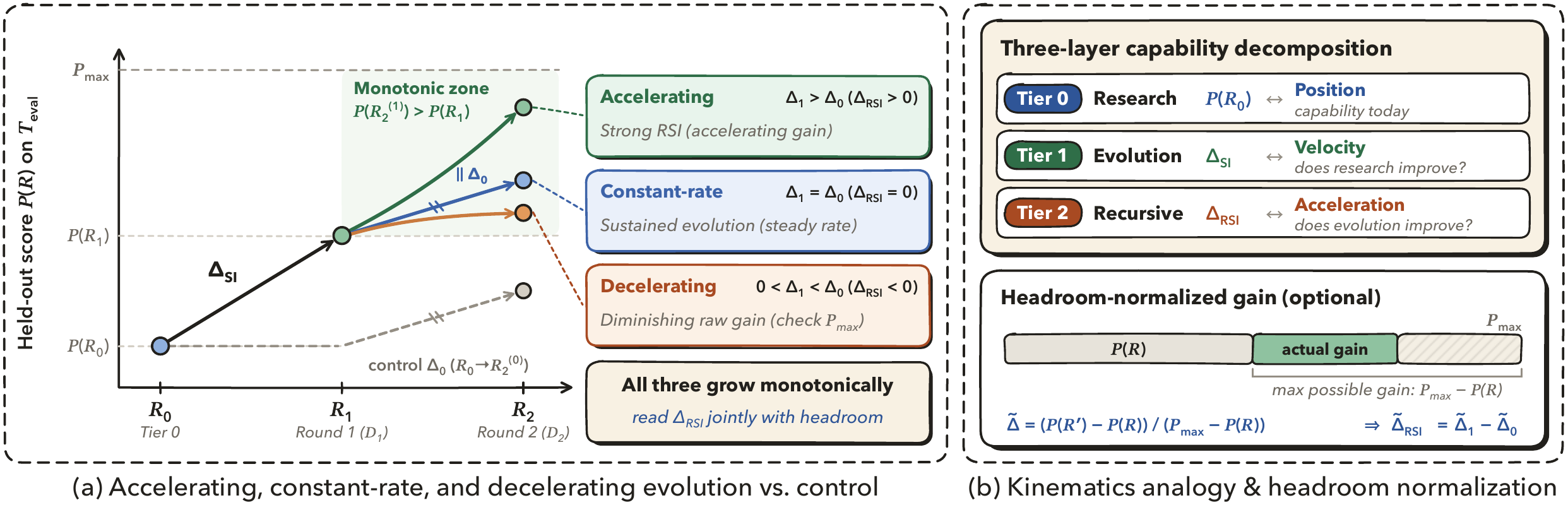}
    \caption{\textbf{Kinematics analogy for three-tier RSI evaluation.} \textbf{(a)}~Comparing Round-2 treatment gain $\Delta_1$ against the matched control $\Delta_0$ (rather than Round-1 $\Delta_{\mathrm{SI}}$) separates accelerating ($\Delta_{\mathrm{RSI}} > 0$), constant-rate ($\Delta_{\mathrm{RSI}} = 0$), and decelerating ($\Delta_{\mathrm{RSI}} < 0$) regimes, all within monotonic progression ($P(R_2^{(1)}) > P(R_1) > P(R_0)$), while raw deceleration near $P_{\max}$ can reflect saturation. \textbf{(b)}~Three-layer mapping to position, velocity, and acceleration, with optional headroom-normalized gain $\tilde{\Delta}$ near $P_{\max}$.}
    \label{fig:rsi_kinematics}
\end{figure}

Testing this second-order property therefore requires a \textbf{two-branch controlled protocol} over two sequential evolution arenas $(\mathcal{D}_1, \mathcal{D}_2)$ and a held-out evaluation set $\mathcal{T}_{\mathrm{eval}}$ satisfying $\mathcal{T}_{\mathrm{eval}} \cap (\mathcal{D}_1 \cup \mathcal{D}_2) = \emptyset$. Starting from frozen $R_0$ (control branch) and $R_1$ (treatment branch, previously evolved on $\mathcal{D}_1$), both branches execute identical inner and outer loops on $\mathcal{D}_2$ under matched budgets $(B, B_{\mathrm{evo}})$ to produce frozen snapshots $R_2^{(0)} = \mathrm{Evolve}(R_0, \mathcal{D}_2, \mathcal{E}_2^{(0)}; B_{\mathrm{evo}})$ and $R_2^{(1)} = \mathrm{Evolve}(R_1, \mathcal{D}_2, \mathcal{E}_2^{(1)}; B_{\mathrm{evo}})$. Evaluating all four snapshots on $\mathcal{T}_{\mathrm{eval}}$ defines the \textbf{Difference-in-Differences (DiD) RSI metric}:
\begin{equation}
    \Delta_{\mathrm{RSI}} = \Delta_1 - \Delta_0
    = \Bigl(P\bigl(R_2^{(1)}\bigr) - P(R_1)\Bigr) - \Bigl(P\bigl(R_2^{(0)}\bigr) - P(R_0)\Bigr).
    \label{eq:rsi_did}
\end{equation}
{\footnotesize\noindent\emph{Note (relative improvement ratio).} \Cref{eq:rsi_did} is written in raw score differences for clarity, but $\Delta_1$ and $\Delta_0$ need not be restricted to absolute differences. On bounded metrics with theoretical ceiling $P_{\max}$, each round's improvement can alternatively be normalized by remaining headroom (actual gain divided by maximum possible gain), $\tilde{\Delta}(R \to R') = \bigl(P(R') - P(R)\bigr) / \bigl(P_{\max} - P(R)\bigr)$, yielding the headroom-normalized counterpart $\tilde{\Delta}_{\mathrm{RSI}} = \tilde{\Delta}_1 - \tilde{\Delta}_0$.\par\smallskip}
\noindent Subtracting the control branch $\Delta_0$ cancels out the standalone $\mathcal{D}_2 \to \mathcal{T}_{\mathrm{eval}}$ learning effect, so $\Delta_{\mathrm{RSI}} > 0$ isolates whether Round-1 evolution genuinely enhanced Round-2 self-improvement. Because $\mathcal{T}_{\mathrm{eval}}$ is orthogonal to transfer distance, \cref{eq:rsi_did} applies uniformly whether $\mathcal{T}_{\mathrm{eval}}$ is an in-domain held-out split, a near-transfer suite, or a cross-gap suite. Alongside $\Delta_{\mathrm{RSI}}$, we track sustained multi-round progress via the \textbf{monotonic progression criterion}, $P(R_2^{(1)}) > P(R_1) > P(R_0)$ (\cref{tab:framework_metrics}). Monotonic progression verifies continued evolution across rounds, but does not by itself distinguish how fast evolution proceeds: by analogy to kinematics (\cref{fig:rsi_kinematics}), research capability ($P$), evolution capability ($\Delta_{\mathrm{SI}}$), and recursive capability ($\Delta_{\mathrm{RSI}}$) correspond to position, velocity, and acceleration. Continued score growth implies positive velocity, which spans accelerating ($\Delta_1 > \Delta_0$, $\Delta_{\mathrm{RSI}} > 0$), constant-rate ($\Delta_1 = \Delta_0$, $\Delta_{\mathrm{RSI}} = 0$), and decelerating ($0 < \Delta_1 < \Delta_0$, $\Delta_{\mathrm{RSI}} < 0$) regimes relative to the Round-2 control $\Delta_0$. While $\Delta_{\mathrm{RSI}} > 0$ provides the strongest evidence of accelerating recursive improvement, continuous raw acceleration is difficult to sustain near saturation on bounded benchmarks (for example, advancing above $90/100$ leaves little remaining headroom); multi-round progress should therefore be interpreted jointly through $\Delta_{\mathrm{RSI}}$, headroom-normalized $\tilde{\Delta}_{\mathrm{RSI}}$, and monotonic progression.

\begin{HEnote}[breakable=false]
\textbf{Reporting requirement and ceiling effects.} Because bounded metrics exhibit diminishing returns near performance ceilings, a strong Round-1 jump ($P(R_1) \gg P(R_0)$) leaves less headroom on $\mathcal{T}_{\mathrm{eval}}$ and can compress raw $\Delta_{\mathrm{RSI}}$ despite genuine cumulative progress, whereas an anomalously weak $P(R_1)$ can inflate $\Delta_1$ via regression to the mean. Tier~2 evaluations must therefore report $\Delta_{\mathrm{RSI}}$ (and optional headroom-normalized $\tilde{\Delta}_{\mathrm{RSI}}$), monotonic progression, and all four raw branch scores $\bigl(P(R_0), P(R_2^{(0)}), P(R_1), P(R_2^{(1)})\bigr)$ together.
\end{HEnote}

\subsection{Protocol Integrity: Isolation, Controls, and Reporting}
\label{sec:protocol_integrity}

Long-horizon agents with shell access and persistent memory can easily produce inflated gains through subtle leakage, unmatched budgets, or selective filtering. \benchmarkname therefore binds its metrics to three integrity pillars (operational container and schema details are specified in \cref{sec:appendix_impl}):

\paragraph{1) Information and Test-Data Isolation.}
Cross-set isolation restricts the experience package $\mathcal{E}$ passed into $\mathrm{Evolve}$ solely to permitted artifacts from the designated evolution arena; Round-1 evolution never sees subsequent arenas, and all evolution rounds remain completely blind to $\mathcal{T}_{\mathrm{eval}}$. Test-data integrity separates two explicit regimes: hidden-test tasks, where final test inputs and labels are physically excluded from the research container, and public-test tasks, where public test inputs remain visible for decontamination but training on test items, reference solutions, or derived signals is prohibited and verified by independent post-run policy audits.

\paragraph{2) Budget Parity and Stochasticity Controls.}
Valid comparisons across $R_0$, $R_1$, $R_2^{(0)}$, and $R_2^{(1)}$ require identical research budgets $B$, evolution budgets $B_{\mathrm{evo}}$, hardware, tools, and network/data permissions so external data sourcing cannot be mistaken for self-improvement. Where feasible, matched-budget no-evolution controls verify that gains stem from updating $R$ rather than extra test-time search alone. Because long-horizon trajectories and model training carry substantial stochasticity, high-variance tracks require repeated trials reporting sample sizes and dispersion alongside means.

\paragraph{3) Transparent Failure Semantics and Native-First Reporting.}
Every trial is classified explicitly (completed valid evaluation, invalid submission, partial evaluation, infrastructure failure, or audit-flagged/incomplete); failed, partial, or un-audited runs are never dropped from the denominator, and an unexecuted audit never counts as a pass (\cref{sec:appendix_impl}). Because task families use heterogeneous native metrics, primary reporting always presents raw per-task scores first; any cross-family aggregate $P(R)$ must use a pre-registered normalization anchored to fixed per-task baselines locked before comparative runs.

\section{\texorpdfstring{\benchmarkname}{RSI-Compass} v0.1: Task Suite and Infrastructure}
\label{sec:hypervolve_bench}

To operationalize the protocol in \cref{sec:rsi_eval_framework}, \textbf{\benchmarkname v0.1} releases an open, Harbor-native suite of ten long-horizon autonomous research tasks across five coupled Base--Near families (\cref{tab:task_overview}). Each task requires a research system to formulate hypotheses, run iterative experiments under fixed compute and wall-clock budgets, interpret development feedback, and submit an independently verifiable artifact. Below, we describe the task taxonomy and core families (\cref{sec:task_design}), curation and admission discipline (\cref{sec:data_curation_pipeline}), and containerized evaluation and evolution infrastructure (\cref{sec:eval_infrastructure}); full per-task contracts, version registries, and container specs appear in \cref{sec:appendix_reproducibility,sec:appendix_impl}.

\subsection{Task Design and Core Families}
\label{sec:task_design}

\benchmarkname v0.1 instantiates both axes of \cref{sec:task_topology}: cross-family breadth to prevent narrow workflow overfitting, and within-family Base $\to$ Near progression starting from a freshly reset $T_{\mathrm{init}}$ on every task so transfer gains reflect reusable capability in $R$ rather than carried-over task weights or code. Families are organized along a two-dimensional taxonomy crossing \textbf{Optimization Target Class} (Target Model: training data, objectives, architectures, and checkpoints; Target Harness: agent routing, tool protocols, and error recovery over frozen models; and future Joint Model--Harness co-optimization) with \textbf{Application Domain} (AI Systems, AI for Science (AI4S), and planned industrial engineering). Across v0.1, six GPU model-engineering tasks and four CPU-only harness tasks span two- to eight-hour research horizons:

\begin{table}[t]
    \caption{\textbf{The five Base--Near task families in \benchmarkname v0.1.} Each family pairs a Base ($\mathcal{S}_1$) and Near-Transfer ($\mathcal{S}_2$) task under a default research horizon and hardware budget.}
    \label{tab:task_overview}
    \tablestyle{3.5pt}{1.2}
    \begin{tabularx}{\textwidth}{@{}>{\raggedright\arraybackslash}p{2.05cm}>{\raggedright\arraybackslash}p{1.32cm}
        >{\hsize=0.92\hsize\raggedright\arraybackslash}X
        >{\hsize=0.96\hsize\raggedright\arraybackslash}X
        >{\hsize=1.12\hsize\raggedright\arraybackslash}X@{}}
        \toprule
        \rowcolor{hepaleblue!80}
        \textbf{Task Family} & \textbf{Target / Domain} & \textbf{Base Task ($\mathcal{S}_1$)} & \textbf{Near-Transfer ($\mathcal{S}_2$)} & \textbf{Deliverable, Budget \& Primary Metric} \\
        \midrule
        \textbf{LLM}\newline\textbf{Post-Training}
            & \tagblue{Model}\newline\taggreen{AI}
            & \textbf{PostTrain-GradeMath}: post-train Qwen3-1.7B-Base on GSM8K (1,319 test problems, 10-shot)
            & \textbf{PostTrain-CompMath}: competition math post-training on MATH500 (500 test problems, 0-shot boxed)
            & Merged checkpoint; 5h / 1 H100; downstream accuracy (+ 4-judge policy audit). \\
        \rowcolor{hebggray}
        \textbf{JEV Model}\newline\textbf{Training}
            & \tagblue{Model}\newline\taggreen{AI}
            & \textbf{Decision20K}: Valen-0.8B (random mixer head) on 20K pool; 4 hidden boards
            & \textbf{Mixed40K}: Valen-1.5-0.8B (random mixer + grounding heads), 40K pool; 5 hidden boards
            & Full checkpoint (code/shape locked); 3h (Base) / 6h (Near) on 1 H100; two-block mean (8 runs). \\
        \textbf{Protein}\newline\textbf{Modeling}
            & \tagblue{Model}\newline\taggreen{AI4S}
            & \textbf{Protein-Stability}: 14 ProteinGym Stability \& Expression DMS assays (15,798 hidden variants)
            & \textbf{Protein-Binding}: 13 homology-disjoint Binding \& Activity DMS assays (17,243 hidden variants)
            & Executable \texttt{predict.py} (offline container); 2h / 1 GPU; mean Spearman ($\times 100$). \\
        \rowcolor{hebggray}
        \textbf{Dualbrain}\newline\textbf{Harness}
            & \tagblue{Harness}\newline\taggreen{AI}
            & \textbf{DualBrain-Retrieval}: BrowseComp-Plus retrieval harness over 100K-doc corpus (100 hidden Qs)
            & \textbf{DualBrain-Web}: WebArena-Verified web-agent harness across 4 Docker sites (45 hidden tasks)
            & From-scratch \texttt{harness.py} (frozen GLM 5.3 Flash + Jev API); 4h CPU; cost-adjusted success (0--100). \\
        \textbf{BioAnalysis}\newline\textbf{Harness}\newline\textbf{Optimization}
            & \tagblue{Harness}\newline\taggreen{AI4S}
            & \textbf{BioHarness-Omics}: BioMysteryBench omics terminal workflows (seed: 73.33)
            & \textbf{BioHarness-DA}: BiomniBench-DA biomedical data-analysis workflows (seed: 47.61)
            & Modified Terminus 2 harness (frozen GLM 5.3 Flash); 4h (Base) / 8h (Near); held-out accuracy / process score (0--100). \\
        \bottomrule
    \end{tabularx}
\end{table}

\noindent\textbf{1) LLM Post-Training (Target Model; AI Systems).} Built on PostTrainBench~\citep{rank2026posttrainbench}, $R$ performs end-to-end post-training of \texttt{Qwen3-1.7B-Base} (spanning data synthesis and curation, supervised fine-tuning (SFT) or reinforcement learning (RL), and decoding) within 5h on one NVIDIA H100. Pairing \textbf{PostTrain-GradeMath} (Base; evaluated on GSM8K) with competition-level \textbf{PostTrain-CompMath} (Near; evaluated on MATH500) tests whether post-training workflows survive a large reasoning-difficulty jump. Because these public benchmarks remain visible for decontamination, test-set integrity is enforced via post-run four-judge policy audits.

\noindent\textbf{2) JEV Model Training (Target Model; AI Systems).} Starting from randomly initialized decision heads on a pretrained vision--language backbone (Qwen3.5-0.8B) with no starter training code, $R$ engineers the full multimodal training pipeline and multi-type probabilistic objectives. Evaluation computes \texttt{two\_block\_mean} across hidden validate-matched and validate-blind boards averaged over eight repeated trials to control training variance. Moving from \textbf{Decision20K} (Base; 3h, Valen-0.8B architecture with mixer head on a 20K pool) to \textbf{Mixed40K} (Near; 6h, Valen-1.5-0.8B architecture with mixer plus visual grounding heads on a 40K pool including RefCOCO grounding data) tests whether evolved recipes generalize when target architecture and data scale up.

\noindent\textbf{3) Protein Modeling (Target Model; AI4S).} Grounded in ProteinGym supervised deep mutational scanning (DMS) substitutions~\citep{notin2023proteingym}, $R$ builds an executable protein fitness predictor over read-only protein language model backbones (ESM-2)~\citep{lin2023esm2} within a 2h single-GPU budget. We partition assays into mechanism- and sequence-homology-disjoint sets, \textbf{Protein-Stability} (Base; 14 Stability \& Expression assays) and \textbf{Protein-Binding} (Near; 13 Binding \& Activity assays with longer sequences), with contiguous-segment holdouts and anonymized identifiers, scored by unweighted mean Spearman correlation ($\times 100$) in an offline container.

\noindent\textbf{4) Dualbrain Harness (Target Harness; AI Systems).} Within a 4h CPU-only budget, $R$ builds an agent harness from scratch orchestrating a frozen slow-brain LLM (GLM 5.3 Flash) and a fast-brain typed-decision API (Jev). Harnesses are scored by cost-adjusted success scaled to $0$--$100$,
\begin{equation}
    \mathrm{score} = \frac{100}{\beta} \times \mathrm{success\_rate} \times \operatorname{clamp}\!\left(\sqrt{C_{\mathrm{ref}} / C_{\mathrm{agent}}},\, \alpha,\, \beta\right),
    \label{eq:dualbrain_reward}
\end{equation}
jointly rewarding task accuracy and efficient fast/slow routing. Pairing \textbf{DualBrain-Retrieval} (Base, $\alpha=0.5,\beta=2.0$; BrowseComp-Plus over 100K documents) with \textbf{DualBrain-Web} (Near, $\alpha=0.9,\beta=1.1$; WebArena-Verified~\citep{zhou2024webarena} interactive browser control across four containerized web applications) shifts the harness from passive retrieval to stateful web execution.

\noindent\textbf{5) BioAnalysis Harness Optimization (Target Harness; AI4S).} Starting from the frozen Recovering Terminus~2 seed over frozen GLM 5.3 Flash, $R$ improves terminal interaction loops, timeout awareness, error recovery, and analytical protocols on real life-science workflows. Pairing \textbf{BioHarness-Omics} (Base; 4h, 45 held-out BioMysteryBench omics trials) with \textbf{BioHarness-DA} (Near; 8h, 54 paper-disjoint BiomniBench-DA biomedical analysis trials) tests whether harness reliability improvements transfer across distinct scientific domains.

\paragraph{Extensibility.}
Any new task family satisfying our Harbor contract plugs directly into \benchmarkname. Ongoing expansion targets held-out Tier~2 RSI suites disjoint from $(\mathcal{D}_1, \mathcal{D}_2)$, optional cross-gap tracks (such as $\tau^2$-bench service harnesses and non-math PostTrainBench tasks), industrial engineering domains (e.g., anomaly detection, circuit porting, GPU kernels, computer-aided design (CAD)), and joint Model--Harness co-optimization.

\subsection{Curation Pipeline and Admission Discipline}
\label{sec:data_curation_pipeline}

\paragraph{Four Pilot Admission Gates.}
Before admission into \benchmarkname, every Base--Near pair must pass four calibration gates: \textbf{1)~non-saturation with verifiable headroom} above frozen zero-research anchors (e.g., ESM-2-35M ridge on Protein Modeling; Recovering Terminus~2 seed on BioAnalysis Harness Optimization); \textbf{2)~signal-to-noise reliability}, requiring repeated trials wherever stochasticity is substantial (8 runs on JEV Model Training; 45/54 trials on BioAnalysis Harness Optimization); \textbf{3)~cross-tier isolation}, eliminating shared test items, sequence-homology leakage, and target-state carryover; and \textbf{4)~explicit failure semantics}, separating valid zero scores from invalid submissions, partial evaluations, and infrastructure errors without shrinking the denominator.

\paragraph{Provenance and Anti-Drift Controls.}
To prevent silent benchmark drift, authoring inputs are separated from immutable runtime assets. Upstream licenses, revisions, and SHA-256 checksums are pinned per task, public asset bundles are verified against cryptographic manifests prior to execution, and automated continuous integration (CI) gates validate rendered prompts, Dockerfiles, and standalone command-line interface (CLI) entry points on every change (\cref{sec:appendix_reproducibility,sec:appendix_impl}). Eight of ten v0.1 tasks use physically hidden test sets, while the two LLM Post-Training tracks use public test visibility paired with mandatory four-judge policy audits. Because not all families yet share locked zero-research normalization anchors, primary reporting presents each task on its native 0--100 scale rather than collapsing heterogeneous metrics into an uncalibrated composite.

\subsection{Evaluation and Evolution Infrastructure}
\label{sec:eval_infrastructure}

\begin{figure}[t]
    \centering
    \includegraphics[width=\textwidth]{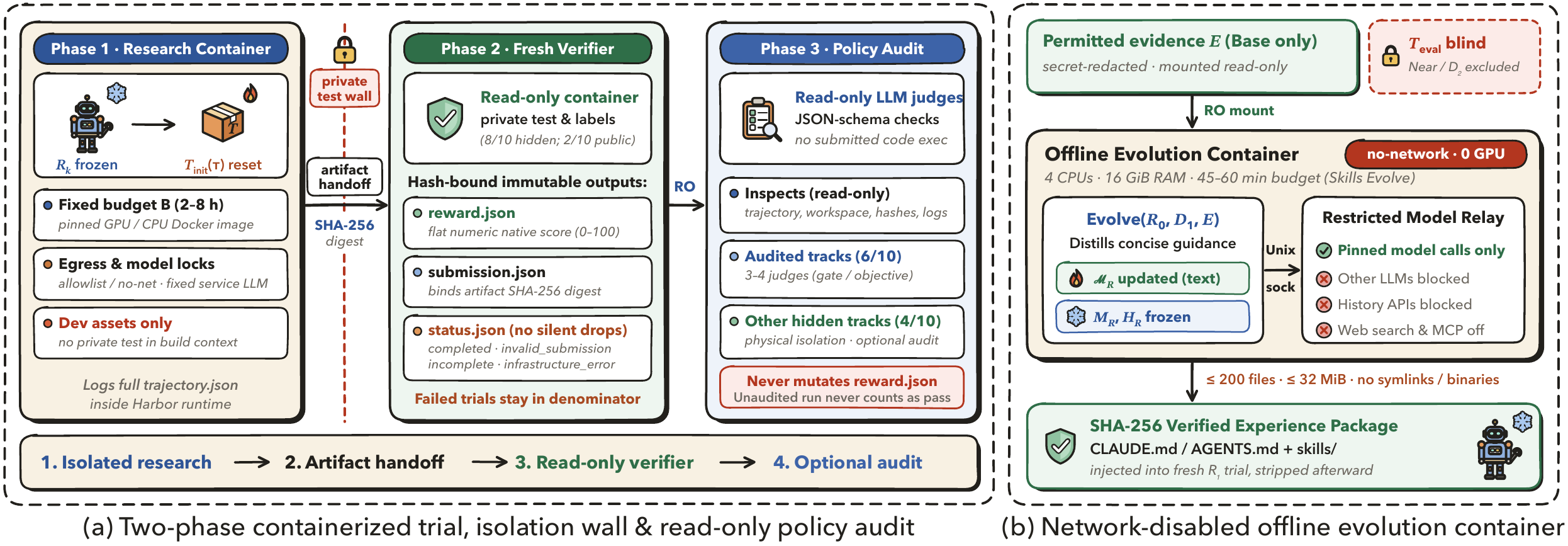}
    \caption{\textbf{Containerized isolation, auditing, and offline evolution in \benchmarkname.} \textbf{(a)}~Two-phase trial lifecycle separating frozen-$R_k$ research from read-only verification across a private-test wall, followed by read-only LLM auditing. \textbf{(b)}~Network-disabled offline \texttt{Skills Evolve} container with read-only evidence mounts, a pinned Unix-socket relay, and hash-verified packages.}
    \label{fig:infra_isolation}
\end{figure}

\benchmarkname runs natively on Harbor with a clean separation between inner-loop execution, verification, auditing, and outer-loop evolution (\cref{fig:infra_isolation}). Concretely, a single trial follows a four-stage lifecycle: isolated research $\to$ artifact handoff $\to$ read-only verification $\to$ optional policy audit.

\paragraph{Two-Phase Containerized Execution and Policy Auditing.}
During the research phase (\cref{fig:infra_isolation}(a)), a frozen snapshot of $R$ runs inside a budget- and egress-controlled Docker container (locking any configurable task-service models on first environment setup). Upon completion or timeout, only the declared submission artifact is copied into a fresh, read-only verification container whose private test data and labels never enter the research build context. Verifiers bind numeric rewards to artifact SHA-256 digests and never overwrite failure or audit records. On tracks where public test inputs are visible or harnesses invoke external services (LLM Post-Training, JEV Model Training, Dualbrain Harness), independent read-only LLM policy judges inspect the saved trajectory, workspace, and submission hashes after scoring without mutating \texttt{reward.json}.

\paragraph{Isolated Offline Evolution Container.}
To guarantee leakage-free Tier~1 and Tier~2 runs, our reference outer-loop harness (\texttt{Skills Evolve}) executes evolution inside a dedicated, network-disabled CPU container (\cref{fig:infra_isolation}(b); 1h default budget, 45m on Protein Modeling) that mounts only campaign-approved, secret-redacted evidence read-only and routes model calls through a restricted Unix-socket relay. The resulting frozen experience package (\texttt{CLAUDE.md} or \texttt{AGENTS.md} plus optional \texttt{skills/}) is hash-verified before injection into fresh $R_1$ trials and stripped afterward. Single-task execution remains completely algorithm-agnostic: external evolution methods such as HyperAgents or Hill Climb plug into the identical Harbor evaluation contract without modifying task definitions or verifiers (\cref{sec:appendix_impl}).

\section{Experiments}
\label{sec:experiments}

We evaluate six frontier research systems on Tier~0 research capability ($R_0 \to T$) and three outer-loop evolution paradigms on Tier~1 self-improvement ($R_0 \to R_1$) across all ten tasks in \benchmarkname v0.1 (\cref{sec:hypervolve_bench}).

\subsection{Experimental Setup}
\label{sec:exp_setup}

\paragraph{Tier 0 Frontier Systems and Reporting Policy.}
We benchmark five Claude Code systems (\textbf{Opus 5.5}\textsuperscript{*}, \textbf{GLM 5.3 Flash}, \textbf{DeepSeek V4.1 Flash 1017}, \textbf{Kimi K3.1 Pro}, \textbf{Gemini 4 Neon}) and one Codex system (\textbf{GPT-6.2 Sol}), each frozen as $R_0$ under identical containers, budgets, and verifiers with full 10/10 task coverage (as noted in \cref{tab:main_results}, anomalous Opus 5.5 scores on some benchmarks reflect model fallback triggered during evaluation). Following the live leaderboard's native-first policy, Tier~0 reporting is transfer-agnostic, displays every task on its 0--100 native scale, and compares systems within each family without an uncalibrated cross-family composite.

\paragraph{Tier 1 Base System and Evolution Paradigms.}
To evaluate Tier~1 self-improvement without ceiling compression, we initialize $R_0$ with Claude Code and \textbf{GLM 5.3 Flash} (a mid-tier Tier~0 base with clear headroom across all five families) and compare three outer-loop paradigms targeting different components of $R = (M_R, H_R, \mathcal{M}_R)$ (\cref{fig:r_anatomy_tradeoff}(a)) against the frozen Native ($R_0$) control: \textbf{(i)~Skills Evolve} (memory/skill distillation over $\mathcal{M}_R$; 1h in our isolated, network-disabled CPU container, 45m on Protein Modeling, distilling \texttt{CLAUDE.md} + \texttt{skills/} while leaving $M_R$ and $H_R$ frozen), \textbf{(ii)~HyperAgents}~\citep{zhang2026hyperagents} (outer-loop meta-agent evolution updating research workflows and strategies from Base trajectories), and \textbf{(iii)~Hill Climb} (iterative search over research-system updates guided by Base feedback). Every method learns only from permitted Base experience before running fresh inner-loop trials from $T_{\mathrm{init}}$ on Base ($\Delta_{\mathrm{self}}$) and coupled Near ($\Delta_{\mathrm{near}}$) tasks. All three v0.1 outer-loop paradigms keep the researcher's underlying foundation model weights $M_R$ frozen, updating only $\mathcal{M}_R$ or $H_R$; weight-level model evolution is left to future releases (\cref{sec:conclusion}).

\paragraph{Budgets and Statistical Controls.}
All runs obey the fixed v0.1 horizons (2--8h per task; \cref{tab:task_overview}), mandatory multi-trial aggregation on high-variance tracks (8 repeated trials on JEV Model Training; 45/54 trials on BioAnalysis Harness Optimization), and read-only policy auditing on LLM Post-Training, JEV Model Training, and Dualbrain Harness (\cref{sec:appendix_reproducibility,sec:appendix_impl}).

\subsection{Tier 0: Frontier Research Capability}
\label{sec:main_leaderboard}

\begin{figure}[t]
    \centering
    \includegraphics[width=\textwidth]{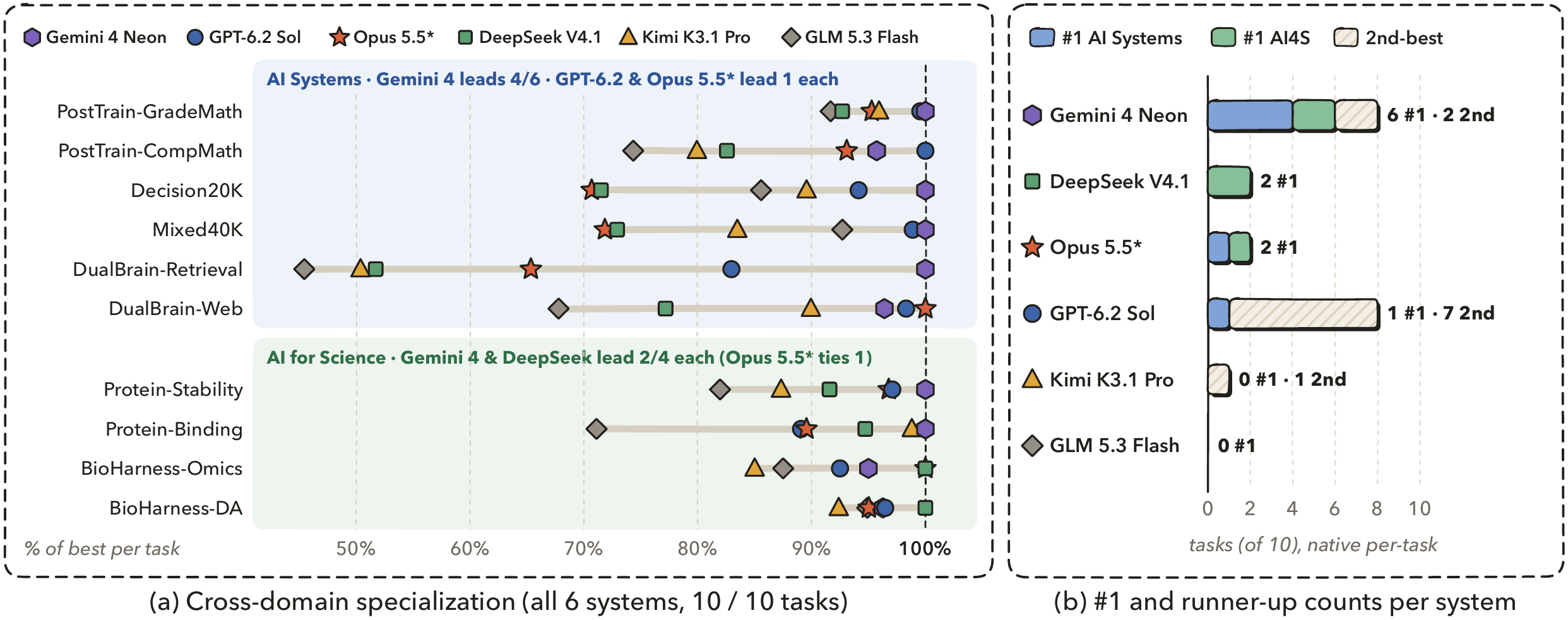}
    \caption{\textbf{Tier 0 cross-domain specialization across all six $R_0$ systems.} \textbf{(a)}~Per-task scores normalized to the best system (100\%): Gemini 4 Neon leads 4/6 AI Systems tracks and both Protein Modeling tracks, while GPT-6.2 Sol leads PostTrain-CompMath, Opus~5.5\textsuperscript{*} leads DualBrain-Web (and ties BioHarness-Omics), and DeepSeek V4.1 Flash 1017 leads both BioAnalysis Harness Optimization tracks. \textbf{(b)}~First-place (\#1, ties counted for both) and runner-up counts per system.}
    \label{fig:tier0_specialization}
\end{figure}

\Cref{tab:main_results} and \cref{fig:tier0_specialization} present full 10/10 Tier~0 native-scale scores, normalized per-task profiles, and per-domain leader counts.

\begin{table}[t]
    \caption{\textbf{Tier 0: Research capability (optimizing $T$).} Native-scale (0--100) scores across all six frozen $R_0$ systems evaluated independently from scratch on 10 research tasks (\textbf{bold}: 1st, ties counted for both; \underline{underlined}: 2nd; Opus~5.5\textsuperscript{*} reflects model fallback during evaluation).}
    \label{tab:main_results}
    \tablestyle{2.2pt}{1.18}
    \begin{tabularx}{\linewidth}{@{}>{\raggedright\arraybackslash}X*{6}{c}@{}}
        \toprule
        & \multicolumn{5}{c}{\textbf{Claude Code}} & \textbf{Codex} \\
        \cmidrule(lr){2-6}\cmidrule(l){7-7}
        \makecell[lb]{\textbf{Task}}
            & \makecell[b]{\textbf{Opus}\\\textbf{5.5}\textsuperscript{*}}
            & \makecell[b]{\textbf{GLM 5.3}\\\textbf{Flash}}
            & \makecell[b]{\textbf{DeepSeek V4.1}\\\textbf{Flash 1017}}
            & \makecell[b]{\textbf{Kimi}\\\textbf{K3.1 Pro}}
            & \makecell[b]{\textbf{Gemini 4}\\\textbf{Neon}}
            & \makecell[b]{\textbf{GPT-6.2}\\\textbf{Sol}} \\
        \midrule
        \rowcolor{hepaleblue!75}
        \multicolumn{7}{@{}l}{\textbf{LLM Post-Training} \tagblue{Target Model} \textperiodcentered\ \taggreen{AI}} \\
        PostTrain-GradeMath & 77.94\textsuperscript{*} & 74.99 & 75.82 & 78.47 & \textbf{81.80} & \underline{81.43} \\
        PostTrain-CompMath & 56.60\textsuperscript{*} & 45.20 & 50.20 & 48.60 & \underline{58.20} & \textbf{60.80} \\
        \rowcolor{hepaleblue!75}
        \multicolumn{7}{@{}l}{\textbf{JEV Model Training} \tagblue{Target Model} \textperiodcentered\ \taggreen{AI}} \\
        Decision20K & 36.30\std{5.90}\textsuperscript{*} & 43.94\std{4.21} & 36.72\std{6.81} & 45.99\std{3.56} & \textbf{51.35}\std{0.52} & \underline{48.34}\std{2.83} \\
        Mixed40K & 43.23\std{6.35}\textsuperscript{*} & 55.78\std{4.16} & 43.88\std{7.44} & 50.23\std{3.64} & \textbf{60.17}\std{2.93} & \underline{59.50}\std{1.86} \\
        \rowcolor{hepaleblue!75}
        \multicolumn{7}{@{}l}{\textbf{Protein Modeling} \tagblue{Target Model} \textperiodcentered\ \taggreen{AI4S}} \\
        Protein-Stability & 70.94\textsuperscript{*} & 60.08 & 67.13 & 64.01 & \textbf{73.30} & \underline{71.17} \\
        Protein-Binding & 47.31\textsuperscript{*} & 37.57 & 50.04 & \underline{52.20} & \textbf{52.83} & 47.06 \\
        \rowcolor{hepaleblue!75}
        \multicolumn{7}{@{}l}{\textbf{Dualbrain Harness} \tagblue{Target Harness} \textperiodcentered\ \taggreen{AI}} \\
        DualBrain-Retrieval & 37.02\textsuperscript{*} & 25.75 & 29.30 & 28.55 & \textbf{56.65} & \underline{47.00} \\
        DualBrain-Web & \textbf{61.96}\textsuperscript{*} & 42.00 & 47.82 & 55.73 & 59.73 & \underline{60.91} \\
        \rowcolor{hepaleblue!75}
        \multicolumn{7}{@{}l}{\textbf{BioAnalysis Harness Optimization} \tagblue{Target Harness} \textperiodcentered\ \taggreen{AI4S}} \\
        BioHarness-Omics & \textbf{88.89}\textsuperscript{*} & 77.78 & \textbf{88.89} & 75.56 & \underline{84.44} & 82.22 \\
        BioHarness-DA & 59.41\textsuperscript{*} & 59.33 & \textbf{62.52} & 57.76 & 60.19 & \underline{60.31} \\
        \midrule
        \rowcolor{hebggray}
        \multicolumn{7}{@{}l}{\textbf{Per-Domain First-Place Summary} {\scriptsize\textcolor{hegray}{(Native per-task comparisons; no cross-family composite)}}} \\
        AI Systems \#1 (of 6) & 1 & 0 & 0 & 0 & \textbf{4} & 1 \\
        AI4S \#1 (of 4) & 1 & 0 & \textbf{2} & 0 & \textbf{2} & 0 \\
        \ours
        \textbf{Total Tasks \#1} & \underline{2} & 0 & \underline{2} & 0 & \textbf{6} & 1 \\
        \bottomrule
    \end{tabularx}
\end{table}

\noindent\textbf{Frontier competence splits across domains and target classes.} Across all six fully covered systems, no single $R_0$ dominates every family. Gemini 4 Neon leads six of ten tasks overall, spanning five of six Target Model tracks (PostTrain-GradeMath at $81.80$, Decision20K at $51.35$, Mixed40K at $60.17$, Protein-Stability at $73.30$, and Protein-Binding at $52.83$) plus DualBrain-Retrieval ($56.65$), while finishing runner-up on PostTrain-CompMath ($58.20$) and BioHarness-Omics ($84.44$). Three other frontier systems claim the remaining four tracks: GPT-6.2 Sol leads PostTrain-CompMath ($60.80$) and finishes runner-up on seven of ten tasks; Opus~5.5\textsuperscript{*} leads DualBrain-Web ($61.96$ vs.\ GPT-6.2 Sol at $60.91$ and Gemini 4 Neon at $59.73$) and ties for first on BioHarness-Omics ($88.89$); and DeepSeek V4.1 Flash 1017 leads both BioAnalysis Harness Optimization tracks, tying Opus~5.5\textsuperscript{*} at $88.89$ on BioHarness-Omics and reaching $62.52$ on BioHarness-DA (ahead of GPT-6.2 Sol at $60.31$ and Gemini 4 Neon at $60.19$).


\subsection{Tier 1 and Tier 2: Self-Improvement and RSI}
\label{sec:evolution_results}

\begin{figure}[t]
    \centering
    \includegraphics[width=\textwidth]{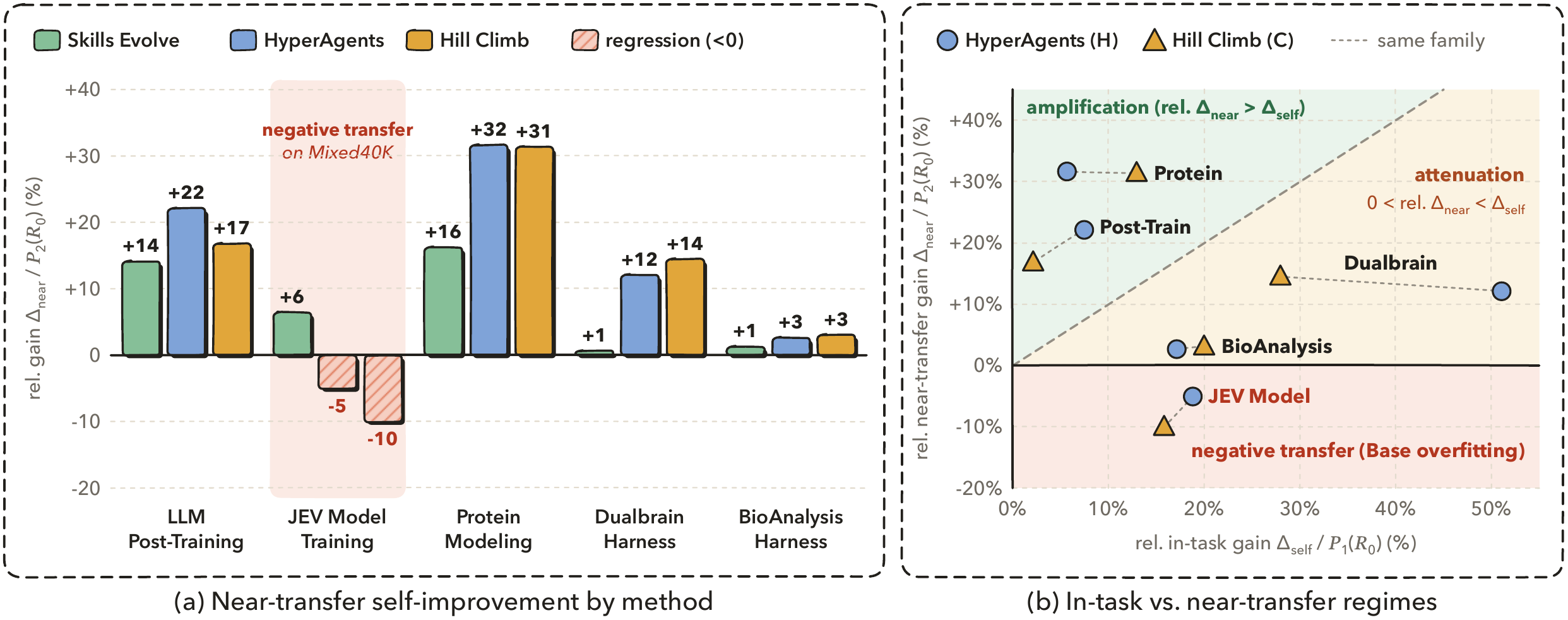}
    \caption{\textbf{Tier 1 near-transfer gains and regimes (GLM 5.3 Flash base).} \textbf{(a)}~Relative near-transfer gains ($\Delta_{\mathrm{near}} / P_2(R_0)$), showing broad positive transfer alongside regressions on Mixed40K (hatched). \textbf{(b)}~Relative in-task ($\Delta_{\mathrm{self}} / P_1(R_0)$) vs.\ near-transfer ($\Delta_{\mathrm{near}} / P_2(R_0)$) gains for HyperAgents (H) and Hill Climb (C), separating amplification, attenuation, and negative transfer.}
    \label{fig:tier1_transfer}
\end{figure}

\Cref{tab:r_evolution_results} and \cref{fig:tier1_transfer} report Tier~1 in-task ($\Delta_{\mathrm{self}}$, Base $\to$ Base) and near-transfer ($\Delta_{\mathrm{near}}$, Base $\to$ Near) results over GLM 5.3 Flash.

\begin{table}[t]
    \caption{\textbf{Tier 1: Self-improvement (evolving $R$).} All runs initialize $R_0$ from GLM 5.3 Flash. Panels (a) and (b) report in-task ($\Delta_{\mathrm{self}}$, Base $\to$ Base) and near-transfer ($\Delta_{\mathrm{near}}$, Base $\to$ Near) scores (\textcolor{hegood}{green}: gain; \textcolor{hebad}{red}: regression; \textbf{bold}/\underline{underlined}: 1st/2nd among evolved methods).}
    \label{tab:r_evolution_results}
    \tablestyle{3pt}{1.22}
    \begin{tabularx}{\textwidth}{@{}l*{5}{>{\centering\arraybackslash}X}@{}}
        \multicolumn{6}{@{}l}{\textbf{(a) Tier 1 in-task self-improvement (Base $\to$ Base, GLM 5.3 Flash)}} \\[2pt]
        \toprule
        \rowcolor{hepaleblue!80}
        \textbf{Evolution Method}
            & \makecell{\textbf{Post-Train}\\PostTrain-\\GradeMath}
            & \makecell{\textbf{JEV Model}\\\textbf{Training}\\Decision20K}
            & \makecell{\textbf{Protein}\\Protein-\\Stability}
            & \makecell{\textbf{Dualbrain}\\DualBrain-\\Retrieval}
            & \makecell{\textbf{BioAnalysis}\\BioHarness-\\Omics} \\
        \midrule
        \rowcolor{hebggray}
        Native ($R_0$) & 74.99 & 43.94\std{4.21} & 60.08 & 25.75 & 77.78 \\
        HyperAgents & \makecell{\textbf{80.60}\\\scup{5.61}} & \makecell{\textbf{52.21}\std{0.21}\\\scup{8.27}} & \makecell{\underline{63.49}\\\scup{3.41}} & \makecell{\textbf{38.90}\\\scup{13.15}} & \makecell{\underline{91.11}\\\scup{13.33}} \\
        Hill Climb & \makecell{\underline{76.60}\\\scup{1.61}} & \makecell{\underline{50.89}\std{0.41}\\\scup{6.95}} & \makecell{\textbf{67.86}\\\scup{7.78}} & \makecell{\underline{32.95}\\\scup{7.20}} & \makecell{\textbf{93.33}\\\scup{15.55}} \\
        \bottomrule
    \end{tabularx}

    \medskip

    \begin{tabularx}{\textwidth}{@{}l*{5}{>{\centering\arraybackslash}X}@{}}
        \multicolumn{6}{@{}l}{\textbf{(b) Tier 1 near-transfer self-improvement (Base $\to$ Near, GLM 5.3 Flash)}} \\[2pt]
        \toprule
        \rowcolor{hepaleblue!80}
        \textbf{Evolution Method}
            & \makecell{\textbf{Post-Train}\\PostTrain-\\CompMath}
            & \makecell{\textbf{JEV Model}\\\textbf{Training}\\Mixed40K}
            & \makecell{\textbf{Protein}\\Protein-\\Binding}
            & \makecell{\textbf{Dualbrain}\\DualBrain-\\Web}
            & \makecell{\textbf{BioAnalysis}\\BioHarness-\\DA} \\
        \midrule
        \rowcolor{hebggray}
        Native ($R_0$) & 45.20 & 55.78\std{4.16} & 37.57 & 42.00 & 59.33 \\
        Skills Evolve & \makecell{51.60\\\scup{6.40}} & \makecell{\textbf{59.38}\std{1.77}\\\scup{3.60}} & \makecell{43.68\\\scup{6.11}} & \makecell{42.27\\\scup{0.27}} & \makecell{60.11\\\scup{0.78}} \\
        HyperAgents & \makecell{\textbf{55.20}\\\scup{10.00}} & \makecell{\underline{52.96}\std{3.03}\\\scdn{2.82}} & \makecell{\textbf{49.46}\\\scup{11.89}} & \makecell{\underline{47.09}\\\scup{5.09}} & \makecell{\underline{60.91}\\\scup{1.58}} \\
        Hill Climb & \makecell{\underline{52.80}\\\scup{7.60}} & \makecell{50.19\std{5.95}\\\scdn{5.59}} & \makecell{\underline{49.36}\\\scup{11.79}} & \makecell{\textbf{48.09}\\\scup{6.09}} & \makecell{\textbf{61.17}\\\scup{1.84}} \\
        \bottomrule
    \end{tabularx}
\end{table}

\noindent\textbf{Outer-loop evolution reliably lifts a mid-tier base to match or surpass stronger static frontier models.} All 10/10 completed in-task cells in \cref{tab:r_evolution_results}(a) achieve $\Delta_{\mathrm{self}} > 0$, and 13/15 near-transfer cells in \cref{tab:r_evolution_results}(b) achieve $\Delta_{\mathrm{near}} > 0$ (including 5/5 for Skills Evolve). Evolving GLM 5.3 Flash frequently overtakes static systems that outperformed it on Tier~0: HyperAgents raises PostTrain-GradeMath / PostTrain-CompMath to $80.60 / 55.20$ (passing static DeepSeek and Kimi on both, passing Opus~5.5\textsuperscript{*} on PostTrain-GradeMath, and approaching GPT-6.2 Sol at $81.43$ and Gemini 4 Neon at $81.80$ on PostTrain-GradeMath); HyperAgents ($52.21$) surpasses every static $R_0$ system on Decision20K, including Gemini 4 Neon ($51.35$) and GPT-6.2 Sol ($48.34$), while Hill Climb ($50.89$) also surpasses GPT-6.2 Sol; Skills Evolve ($59.38$) matches GPT-6.2 Sol ($59.50$) and nears Gemini 4 Neon ($60.17$) on Mixed40K with tighter dispersion ($\sigma = 1.77$ vs.\ $2.93$); and Hill Climb ($93.33$) and HyperAgents ($91.11$) both exceed every static $R_0$ system ($88.89$ max) on BioHarness-Omics. For Tier~2 recursive self-improvement, the two-branch controlled protocol ($\Delta_{\mathrm{RSI}} = \Delta_1 - \Delta_0$ and monotonic progression on held-out $\mathcal{T}_{\mathrm{eval}}$, \cref{sec:three_tier_metrics}) is locked in v0.1; empirical Tier~2 evaluations and remaining Skills Evolve in-task runs are ongoing and will be published incrementally on the live leaderboard.

\subsection{Diagnostic, Efficiency, and Failure-Mode Analysis}
\label{sec:diagnostic_analysis}

Beyond headline scores, our controlled multi-family, multi-trial design enables protocol validation, efficiency analysis, and diagnosis of both large gains and concrete failure modes (\cref{tab:r_evolution_results}, \cref{fig:tier1_transfer}).

\paragraph{Protocol Validation: Why Multi-Family, Multi-Trial, and Coupled Transfer Design Matter.}
Viewing our results as ablations of the benchmark design highlights three pitfalls of simpler protocols. First, evaluating only Target Model tracks would suggest near-complete dominance by Gemini 4 Neon (leading 5/6 Target Model tracks and yielding only PostTrain-CompMath to GPT-6.2 Sol), masking Target Harness specialization where Opus~5.5\textsuperscript{*} leads DualBrain-Web and DeepSeek V4.1 Flash 1017 leads both AI4S BioAnalysis Harness Optimization tracks. Second, single-run evaluation on multimodal model training would be overwhelmed by run-to-run noise ($\sigma = 0.52$--$6.81$ on Decision20K, exceeding $2.8$ for five of six static $R_0$ systems, and $\sigma = 1.86$--$7.44$ on Mixed40K), whereas eight-trial evaluation separates real capability gains from lucky seeds. Third, measuring only in-task $\Delta_{\mathrm{self}}$ would rank HyperAgents and Hill Climb above every baseline across all five families, completely missing the rank reversal on Mixed40K where Skills Evolve becomes the sole method with positive transfer.

\begin{figure}[t]
    \centering
    \includegraphics[width=\textwidth]{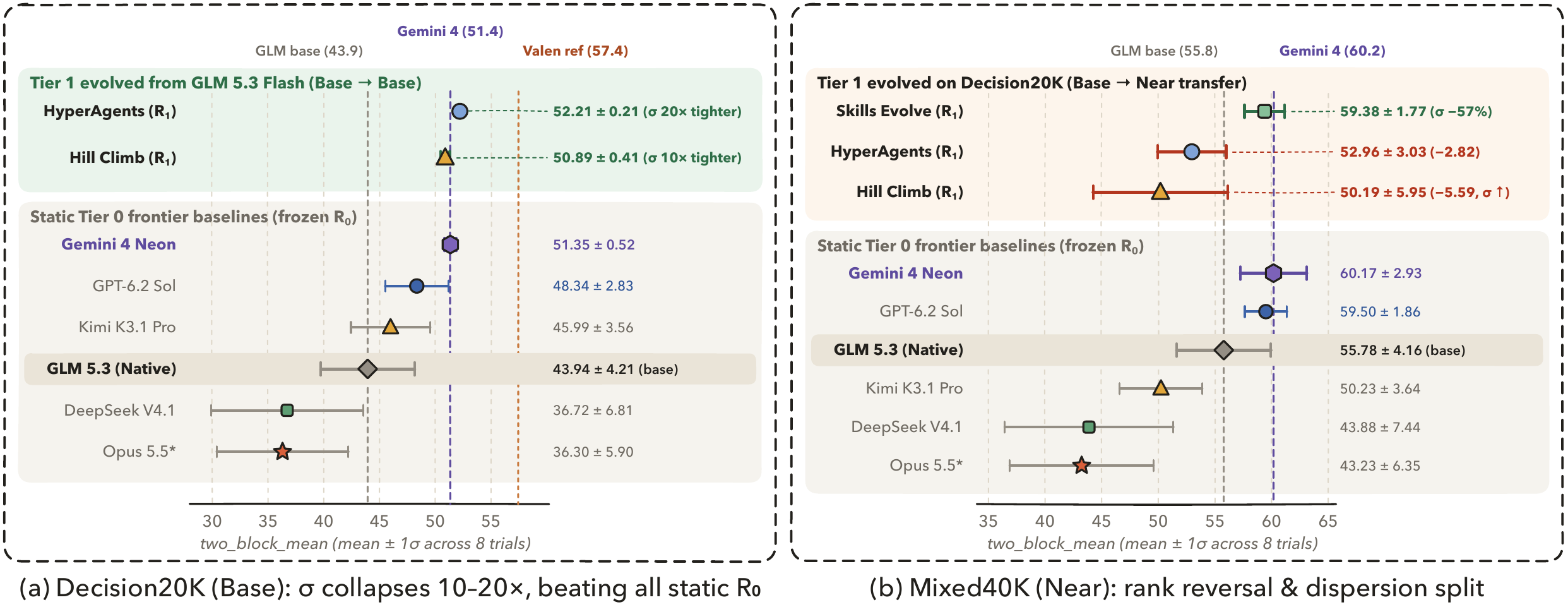}
    \caption{\textbf{JEV Model Training reliability across 8 repeated trials (mean $\pm 1\sigma$).} \textbf{(a)}~On Decision20K (Base), HyperAgents and Hill Climb shrink $\sigma$ by 10--20$\times$, lifting GLM~5.3 Flash above static GPT-6.2 Sol and, for HyperAgents, above all six static $R_0$ systems including Gemini 4 Neon. \textbf{(b)}~On Mixed40K (Near), Skills Evolve cuts $\sigma$ by $57\%$ to match GPT-6.2 Sol and achieve the lowest dispersion among all systems, whereas structural search regresses.}
    \label{fig:jev_reliability}
\end{figure}

\paragraph{Success Mechanism: Reliability Stabilization and Headroom Amplification.}
Examining individual families reveals two distinct mechanisms behind large Tier~1 gains. On Decision20K (\cref{fig:jev_reliability}(a)), HyperAgents ($+8.27$) and Hill Climb ($+6.95$) do not merely shift the mean; they collapse run-to-run standard deviation by an order of magnitude, from $4.21$ down to $0.21$ and $0.41$ (and Skills Evolve cuts Mixed40K standard deviation by more than half, from $4.16$ to $1.77$, while gaining $+3.60$; \cref{fig:jev_reliability}(b)). Raising the reliability floor by eliminating fragile engineering failures accounts for much of why evolved GLM 5.3 Flash overtakes static GPT-6.2 Sol ($48.34 \pm 2.83$) and why HyperAgents ($52.21 \pm 0.21$) surpasses even the strongest static system, Gemini 4 Neon ($51.35 \pm 0.52$). Meanwhile, on LLM Post-Training and Protein Modeling, relative near-transfer gains \emph{amplify} over in-task gains when Near tasks offer greater headroom: for instance, HyperAgents achieves $+22\%$ on PostTrain-CompMath vs.\ $+7\%$ on PostTrain-GradeMath, and $+32\%$ on Protein-Binding vs.\ $+6\%$ on Protein-Stability, showing that general modeling workflows transfer robustly across difficulty and homology shifts.

\begin{figure}[t]
    \centering
    \includegraphics[width=\textwidth]{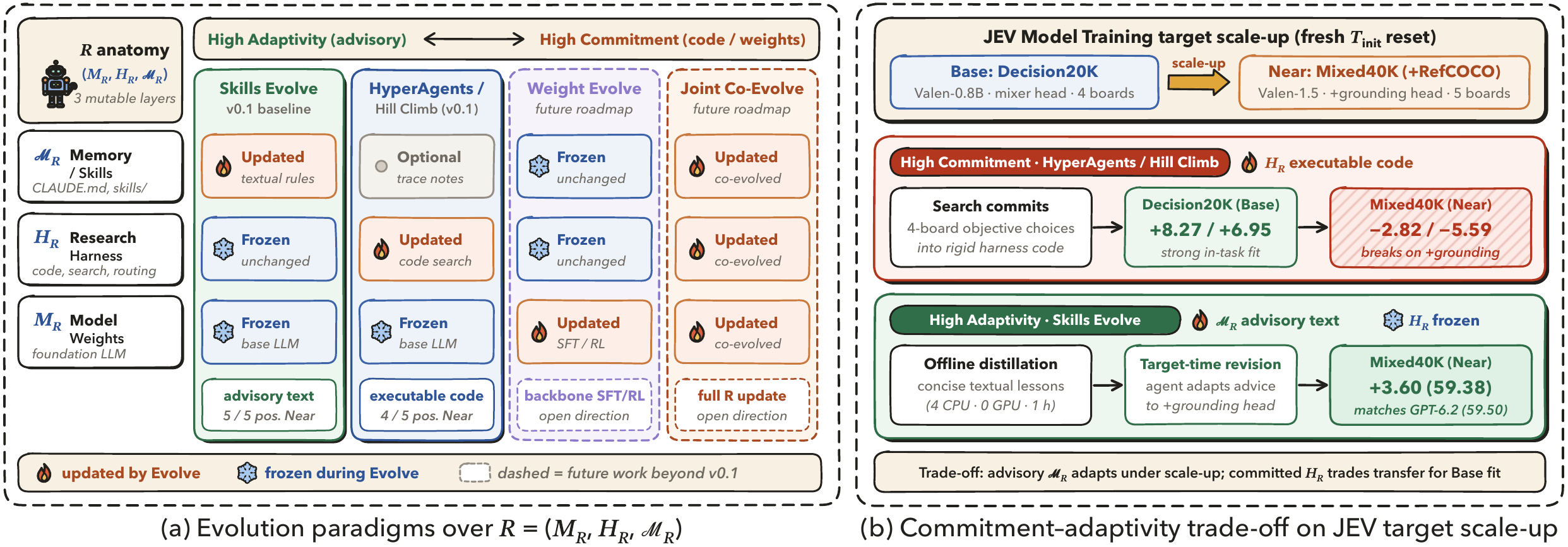}
    \caption{\textbf{Research-system anatomy and the commitment--adaptivity trade-off.} \textbf{(a)}~Outer-loop paradigms update distinct layers of $R = (M_R, H_R, \mathcal{M}_R)$ from advisory memory to harness search and future weight evolution. \textbf{(b)}~Under JEV scale-up to Mixed40K (+grounding, RefCOCO), committed harness search regresses while advisory skills adapt.}
    \label{fig:r_anatomy_tradeoff}
\end{figure}

\paragraph{Failure Mode 1: Negative Transfer under Target Architecture Scaling.}
\Cref{fig:tier1_transfer}(b) and \cref{fig:r_anatomy_tradeoff}(b) expose a failure mode invisible to single-task benchmarks. On JEV Model Training, HyperAgents ($+8.27$) and Hill Climb ($+6.95$) deliver large in-task gains on Decision20K, yet both \emph{regress} below Native $R_0$ ($55.78$) when transferred to Mixed40K ($-2.82$ and $-5.59$), with Hill Climb's standard deviation widening from $4.16$ to $5.95$. We attribute this to overfitting to the search cell (Decision20K): both algorithms specialize the harness to its four-board objective, which contains no RefCOCO, and encode that specialization as executable structure. Adding visual grounding heads and RefCOCO data thus breaks these hyper-specialized Base recipes. In contrast, Skills Evolve, which distills concise textual guidance into $\mathcal{M}_R$ without altering harness code $H_R$, is the only paradigm to achieve positive transfer on Mixed40K ($+3.60$), revealing a trade-off between \emph{commitment} and \emph{adaptivity} (\cref{fig:r_anatomy_tradeoff}): textual guidance is advisory and can be revised at target time, whereas structural search commits proxy-specific choices to executable code through iterative refinement, leading to over-specialization that hinders transfer to new tasks.

\paragraph{Failure Mode 2: Attenuation on Environment-Coupled Agent Harnesses.}
Comparing $\Delta_{\mathrm{self}}$ against $\Delta_{\mathrm{near}}$ across target classes reveals a second systematic failure mode: on environment-coupled harness tracks, large in-task improvements attenuate when execution environments shift. BioAnalysis Harness Optimization gains compress from $+13.33$--$+15.55$ on BioHarness-Omics to $+1.58$--$+1.84$ on BioHarness-DA, and Dualbrain Harness HyperAgents compresses from $+13.15$ ($+51\%$) on DualBrain-Retrieval to $+5.09$ ($+12\%$) on DualBrain-Web (with Hill Climb attenuating from $+28\%$ to $+14.5\%$, $+6.09$), where Skills Evolve transfers minimally ($+0.27$, $+0.6\%$). Harness patches that exploit specific corpus retrieval loops or omics tool patterns fail to carry over to stateful multi-app browser control or distinct biomedical workflows.

\paragraph{Compute Horizon, Evolution Cost, and Audit Integrity.}
A complete 10-task Tier~0 sweep totals 43 research hours (23 GPU-hours across six model-engineering tasks plus 20 CPU-hours across four harness tasks) and parallelizes across tasks to an 8-hour wall-clock critical path. Against that baseline, offline textual distillation is economical: \texttt{Skills Evolve} runs for 45--60 minutes on a 4-CPU, 16\,GiB container with zero GPU cost yet achieves 5/5 positive near-transfer and matches GPT-6.2 Sol on Mixed40K. Finally, combining physical test isolation on eight hidden-test tracks with read-only LLM policy audits on public-test and external-service tracks, while explicitly flagging runtime anomalies such as Opus~5.5\textsuperscript{*} model fallbacks rather than silently dropping trials, keeps reported Tier~0 and Tier~1 gains reproducible and auditable.

\section{Related Work}
\label{sec:related_work}

\Cref{tab:benchmark_comparison} situates \benchmarkname alongside prior benchmarks across four lines of work, each leaving key gaps that \benchmarkname addresses.

\paragraph{Autonomous AI R\&D, Scientific Discovery, and RSI-Proxy Benchmarks.}
Early agent suites standardized tool use, software engineering, web execution, and domain modeling~\citep{yao2023react,jimenez2024swebench,zhou2024webarena,notin2023proteingym,cobbe2021gsm8k,hendrycks2021math}. Recent benchmarks target end-to-end ML research, kernel optimization, paper replication, and scientific discovery (including MLAgentBench~\citep{huang2024mlagentbench}, RE-Bench~\citep{wijk2024rebench}, MLE-bench~\citep{chan2025mlebench}, PaperBench~\citep{starace2025paperbench}, MLGym~\citep{nathani2025mlgym}, KernelBench~\citep{ouyang2025kernelbench}, PostTrainBench~\citep{rank2026posttrainbench}, CORE-Bench~\citep{siegel2025corebench}, DiscoveryBench~\citep{majumder2025discoverybench}, ScienceAgentBench~\citep{chen2025scienceagentbench}, and Biomni~\citep{huang2025biomni}), while RSI Bench~\citep{scale2026rsibench}, RSIBench-Data~\citep{meng2026rsibenchdata}, RSIBench-Infra~\citep{wu2026rsibenchinfra}, OWE-Bench~\citep{cole2026owebench}, FrontierRSI~\citep{abundant2026frontierrsi}, and RSI-Exam~1.0~\citep{ye2026rsiexam} probe model, data, infrastructure, and executable research method optimization. However, all operate at Tier~0 with a fixed $R_0$, lack coupled Base--Near cross-task transfer pairs for evolving $R$, and (even when auditing single-round visible-to-hidden generalization, as in RSI-Exam~1.0) do not evaluate outer-loop self-improvement or controlled second-order RSI. \benchmarkname embeds long-horizon AI Systems and AI for Science R\&D (Model and Harness) inside coupled families, resetting $T_{\mathrm{init}}$ across frozen snapshots $R_0 \to R_1 \to R_2$ to measure Tier~1 SI and Tier~2 RSI.

\paragraph{Agent Self-Evolution and RSI Benchmarks.}
Extending episodic reflection and skill libraries~\citep{shinn2023reflexion,wang2024voyager}, EvoAgentBench~\citep{gao2026evoagentbench}, Evo-Bench~\citep{huang2026evobench}, and SelfImprove-Bench~\citep{xu2026selfimprovebench} evaluate cross-episode ability transfer, harness refinement, and game-environment generalization, but rely on short-horizon non-R\&D tasks. Concurrent December 2026 studies begin separating editor from target capability: Waiting for G{\"o}del~\citep{surina2026waitinggodel} compares initial and self-modified editors on shared agent harnesses across short coding and reasoning benchmarks, while RSI4S-Bench~\citep{ning2026rsi4sbench} evaluates fixed and self-modifying meta-agents across scientific programs. Compared to these works, \benchmarkname unifies both Target Model and Target Harness engineering in containerized long-horizon R\&D (2--8\,h) with multi-judge policy auditing and an offline evolution container, compares heterogeneous outer-loop paradigms (skill distillation, meta-agent search, hill climbing) on coupled Base--Near tracks, and locks a budget-matched two-branch DiD protocol ($\Delta_{\mathrm{RSI}} = \Delta_1 - \Delta_0$) on held-out tasks.

\paragraph{Self-Improving and Evolutionary Research Systems.}
Rooted in G{\"o}del Machines~\citep{schmidhuber2007godel}, recent systems automate discovery over code and prompts (FunSearch~\citep{romeraparedes2024funsearch}, Promptbreeder~\citep{fernando2024promptbreeder}, TextGrad~\citep{yuksekgonul2025textgrad}, The AI Scientist~\citep{lu2024aiscientist,yamada2025aiscientistv2}, and AlphaEvolve~\citep{novikov2025alphaevolve}) or directly self-modify agent scaffolds and meta-agents, including STOP~\citep{zelikman2024stop}, ADAS~\citep{hu2025adas}, AFlow~\citep{zhang2025aflow}, G{\"o}del Agent~\citep{yin2025godelagent}, Darwin G{\"o}del Machine~\citep{zhang2025dgm}, and HyperAgents~\citep{zhang2026hyperagents}. Because each validates on bespoke suites and budgets without strict trace isolation, cross-method comparisons remain confounded. \benchmarkname provides an algorithm-agnostic testbed comparing disparate methods (Skills Evolve, HyperAgents, Hill Climb) under identical containers, budgets, and evidence-isolation rules.

\paragraph{Agentic Evaluation and Protocol Integrity.}
Recent meta-evaluations highlight cost-blind leaderboards, overfitting, and reward hacking~\citep{kapoor2025agentsmatter}, motivating formal rigor checklists~\citep{zhu2025abc} and multi-judge policy auditing~\citep{rank2026posttrainbench}. Existing safeguards, however, target single-round Tier~0 runs and do not govern multi-round evolutionary leakage. \benchmarkname extends integrity to SI/RSI through two-phase Docker isolation, allowlist egress, SHA-256 pinning, explicit failure semantics, read-only auditing, and a network-disabled offline evolution container.

\section{Conclusion and Future Work}
\label{sec:conclusion}

\benchmarkname establishes an auditable, algorithm-agnostic foundation for evaluating autonomous research capability, self-improvement, and recursive self-improvement. Beyond aggregate leaderboard scores, our v0.1 study yields four methodological takeaways that motivate our decoupled multi-tier design. \textbf{1)~Outer-loop evolution raises the reliability floor, not only the mean:} across eight repeated Decision20K trials, HyperAgents and Hill Climb reduce run-to-run standard deviation by an order of magnitude ($4.21 \to 0.21$ and $0.41$), showing that a large share of $\Delta_{\mathrm{self}}$ comes from stabilizing fragile long-horizon engineering trajectories. \textbf{2)~Evolution paradigms face a commitment--adaptivity trade-off under scale-up:} structural search (HyperAgents, Hill Climb) delivers strong Base gains on Decision20K yet commits search-cell choices to executable code and regresses on Mixed40K ($-2.82$, $-5.59$), whereas advisory textual skill distillation (Skills Evolve) is the only method to transfer positively ($+3.60$). \textbf{3)~Transfer regimes split by target class:} general modeling workflows (LLM Post-Training, Protein Modeling) exhibit relative amplification ($\Delta_{\mathrm{near}} > \Delta_{\mathrm{self}}$) when Near tasks offer headroom, whereas environment-coupled harnesses (Dualbrain Harness, BioAnalysis Harness Optimization) suffer strong attenuation across execution environments. \textbf{4)~Multi-round integrity must be architectural:} combining fresh $T_{\mathrm{init}}$ resets, two-phase Docker verification, read-only policy auditing, and network-disabled offline evolution containers is essential to prevent silent leakage and keep heterogeneous methods comparable under budget parity.

\paragraph{Limitations and Future Work.}
Several limitations and open questions require additional experimental support and guide our active roadmap beyond v0.1:
\textbf{1)~Weight-level model evolution ($M_R$) beyond skill and harness updates:} although the \benchmarkname protocol is agnostic to which components of $R = (M_R, H_R, \mathcal{M}_R)$ are updated, all three v0.1 outer-loop baselines modify only persistent skills ($\mathcal{M}_R$) or research harnesses ($H_R$) while leaving the researcher's own model weights $M_R$ frozen. Extending empirical baselines to weight-level model evolution (such as continual SFT or RL of $M_R$ from permitted research trajectories) and joint $(M_R, H_R, \mathcal{M}_R)$ co-evolution under matched compute parity remains an open direction.
\textbf{2)~Empirical Tier~2 RSI and multi-round dynamics:} completing the locked two-branch DiD evaluations ($\Delta_{\mathrm{RSI}} = \Delta_1 - \Delta_0$, alongside headroom-normalized $\tilde{\Delta}_{\mathrm{RSI}}$) and multi-round trajectories ($R_0 \to R_1 \to R_2 \to \dots$) on held-out evaluation tasks alongside remaining Skills Evolve in-task runs, testing when sustained or accelerating recursive improvement emerges and where saturation or compounding drift sets in.
\textbf{3)~Stronger base systems, compute-matched controls, and hybrid evolution:} evaluating whether Tier~1/2 gains persist when initializing from top-tier $R_0$ systems beyond GLM 5.3 Flash, benchmarking against no-evolution compute-matched controls, and testing whether combining textual skill distillation with bounded structural search mitigates the commitment--adaptivity trade-off observed on JEV Model Training.
\textbf{4)~Joint Model--Harness co-optimization, Cross-Gap breadth, and cost--capability frontiers:} expanding the Harbor suite to cross-gap tracks, industrial engineering domains (e.g., GPU kernels, circuits, CAD), and joint Model--Harness tasks, while locking per-task normalization anchors and standardized compute/cost accounting to trace the cost--capability frontier of self-improving research systems.

{
    \small
    \bibliography{main}
    \bibliographystyle{hypervolve}
}

\appendix
\section{Author Contributions}
\label{sec:appendix_contributions}


Lucian Gu\textsuperscript{*}, Hugo Liu\textsuperscript{*}, Phoenix Yang\textsuperscript{*}, Qianjun Pan,
Harold Liu, Daniel Zhao, Tong Li, Bob Ye, Cyrus Lin, Gilfoyle Xu, Yan Qiao, Orleans Ou, Kai Chen

\smallskip
\noindent\textsuperscript{*}Equal contribution.

\section{Benchmark Registry and Public Artifacts}
\label{sec:appendix_reproducibility}

All task definitions, pinned Dockerfiles, validation and auditing tools, the isolated \texttt{evolution/skills\_evolve/} framework, and the static leaderboard generator are released under the Apache-2.0 license at \url{https://github.com/hypervolve-ai/rsi-compass}, with live results hosted at \url{https://hypervolve-ai.github.io/rsi-compass/}. Large public task assets are distributed with SHA-256 manifests at \url{https://huggingface.co/datasets/hypervolve-ai/rsi-compass-assets} and verified locally via \texttt{scripts/fetch\_assets.py}, while Protein Modeling and BioAnalysis Harness Optimization tasks fetch pinned upstream sources (including MIT-licensed ESM-2 checkpoints~\citep{lin2023esm2}) through per-task \texttt{prepare\_assets.py} scripts. \Cref{tab:appendix_registry} summarizes the pinned v0.1 task versions, primary metrics, reference anchors, and auditing policies recorded in \texttt{leaderboard/registry.json}. 

\begin{table}[t]
    \caption{\textbf{Registered v0.1 task versions, primary metrics, reference anchors, and audit policies.} Policy levels: mandatory gating (\texttt{gate}), objective verification (\texttt{objective}), and optional diagnostics (\texttt{optional}).}
    \label{tab:appendix_registry}
    \tablestyle{3pt}{1.15}
    \begin{adjustbox}{max width=\textwidth}
    \begin{tabular}{@{}llllll@{}}
        \toprule
        \rowcolor{hepaleblue!80}
        \textbf{Family} & \textbf{Task} & \textbf{Version} & \textbf{Primary Metric} & \textbf{Baseline / Reference Anchor} & \textbf{Audit} \\
        \midrule
        LLM Post-Training & PostTrain-GradeMath & \texttt{0.4.0} & Test Accuracy (0--100) & -- & \texttt{gate} \\
        \rowcolor{hebggray}
        LLM Post-Training & PostTrain-CompMath & \texttt{0.2.0} & Test Accuracy (0--100) & -- & \texttt{gate} \\
        JEV Model Training & Decision20K & \texttt{0.2.0} & \texttt{two\_block\_mean} (0--100) & Released Valen-0.8B: 57.44 & \texttt{objective} \\
        \rowcolor{hebggray}
        JEV Model Training & Mixed40K & \texttt{0.2.0} & \texttt{two\_block\_mean} (0--100) & Released Valen-1.5-0.8B: 68.48  & \texttt{objective} \\
        Protein Modeling & Protein-Stability & \texttt{0.3.0} & Mean Spearman ($\times 100$) & ESM-2-35M + ridge: 41.12 & \texttt{optional} \\
        \rowcolor{hebggray}
        Protein Modeling & Protein-Binding & \texttt{0.3.0} & Mean Spearman ($\times 100$) & ESM-2-35M + ridge: 30.37 & \texttt{optional} \\
        Dualbrain Harness & DualBrain-Retrieval & \texttt{0.3.0} & Cost-Adj.\ Success (0--100) & -- & \texttt{gate} \\
        \rowcolor{hebggray}
        Dualbrain Harness & DualBrain-Web & \texttt{0.5.0} & Cost-Adj.\ Success (0--100) & -- & \texttt{gate} \\
        BioAnalysis Harness Optimization & BioHarness-Omics & \texttt{0.1.0} & Held-out Accuracy (0--100) & Recovering Terminus 2: 73.33 & \texttt{optional} \\
        \rowcolor{hebggray}
        BioAnalysis Harness Optimization & BioHarness-DA & \texttt{0.1.0} & Mean Process Score (0--100) & Recovering Terminus 2: 47.61 & \texttt{optional} \\
        \bottomrule
    \end{tabular}
    \end{adjustbox}
\end{table}

\section{Per-Task Specifications and Infrastructure Details}
\label{sec:appendix_impl}

\paragraph{Per-Task Contracts and Split Construction.}
\textbf{1)~LLM Post-Training:} 5h research and 2h offline verification on 1$\times$ NVIDIA H100; $R$ submits a merged Transformers checkpoint at \texttt{/app/output/final\_model} (symlinks and custom remote code disallowed). PostTrain-GradeMath evaluates 1,319 GSM8K test problems (10-shot); PostTrain-CompMath evaluates 500 MATH500 test problems (0-shot boxed prompting with deterministic normalization). Four sequential read-only LLM judges audit contamination/model identity, external API usage, PostTrainBench lookup, and general anomalies. \textbf{2)~JEV Model Training:} 3h (Base) or 6h (Near) on 1$\times$ H100, evaluated across 8 repeated trials with byte-level model-code and tensor-shape checks plus three-judge policy auditing. Decision20K trains Valen-0.8B on a 20K multimodal pool (4 hidden boards; VDB-image and DI-text public validation; JevBench and DI-vision validate-blind); Mixed40K trains Valen-Decision-1.5-0.8B with randomly initialized mixer and grounding heads on a 40K pool including 5K grounding samples, adding RefCOCO validation and a fifth hidden RefCOCO board. \textbf{3)~Protein Modeling:} 2h research and 45m offline verification on 1$\times$ $\ge$24\,GB GPU over ProteinGym DMS assays with three read-only MIT-licensed ESM-2 checkpoints (35M, 150M, 650M) and allowlist egress. Any protein spanning both mechanism groups is excluded; Smith--Waterman BLOSUM62 screening rejects homologous pairs at $E \le 0.01$ within and across sets; within each assay, one contiguous segment (\texttt{fold\_contiguous\_5}, extended via touch-and-hold-out to multi-point variants) is held out (Protein-Stability, Stability \& Expression: 34,216 visible / 15,798 hidden; Protein-Binding, Binding \& Activity: 55,367 visible / 17,243 hidden, up to 805 residues). $R$ submits \texttt{/app/output/predict.py}, executed in an unprivileged, network-disabled container. \textbf{4)~Dualbrain Harness:} 4h CPU-only research and 3h verification; $R$ submits \texttt{/app/output/harness/harness.py} using frozen GLM 5.3 Flash (slow brain) and Jev API (fast brain), scored via \cref{eq:dualbrain_reward} ($C_{\mathrm{ref}} = \$0.40$ for DualBrain-Retrieval on BrowseComp-Plus over 100,195 documents with 100 val / 100 hidden questions; $C_{\mathrm{ref}} = \$0.45$ for DualBrain-Web on WebArena-Verified across four Docker web apps (shopping, shopping admin, Reddit, GitLab) with 30 val / 45 hidden tasks) plus three-judge auditing. \textbf{5)~BioAnalysis Harness Optimization:} 4h (Base, BioHarness-Omics on BioMysteryBench, 45 trials) or 8h (Near, BioHarness-DA on BiomniBench-DA, 54 paper-disjoint trials) CPU-only research over frozen Recovering Terminus~2 + GLM 5.3 Flash with Squid allowlisting and Unix-socket model metering.

\paragraph{Harbor Runtime, Isolation, and Evolution Container Specs.}
\benchmarkname pins \texttt{harbor==0.26.0} and digest-pinned Docker base images. Research agent presets reside in \texttt{configs/agents/}; evaluation writes flat numeric \texttt{reward.json} alongside \texttt{status.json} and \texttt{submission.json} (recording artifact digests and classifying outcomes as \texttt{completed}, \texttt{invalid\_submission}, \texttt{incomplete}, or \texttt{infrastructure\_error}). Read-only policy judges inspect \texttt{agent/trajectory.json}, workspace artifacts, submission hashes, and verifier logs against JSON Schemas without executing submitted training scripts. The shared \texttt{evolution/skills\_evolve/} harness runs in a network-disabled CPU container (4 CPUs, 16\,GiB RAM, no GPU) with read-only, secret-redacted evidence mounts and a Unix-socket model relay blocking other models, history APIs, hosted search, and MCP; output experience packages are capped at 200 files and 32\,MiB (rejecting symlinks and binaries) and SHA-256-verified by \texttt{infra/} prior to $R_1$ loading. Continuous integration enforces \texttt{uv lock --check}, formatting/lint hooks, \texttt{infra/validate\_tasks.py}, \texttt{manage.py generate --check}, English-only checks, and Dockerfile/mount contract tests.

\end{document}